\documentclass[journal]{IEEEtran}

\usepackage{amsmath,amssymb,amsfonts,amsthm,amscd,mathtools}

\usepackage{graphicx}
\usepackage{subcaption}
\usepackage{float}

\usepackage{booktabs}
\usepackage{supertabular}

\usepackage{algorithm}
\usepackage[noend]{algpseudocode}
\usepackage{algcompatible}
\usepackage{hyperref}
\usepackage{url}

\usepackage{microtype}
\usepackage{nicefrac}

\usepackage{csquotes}
\usepackage{makeidx}

\graphicspath{{media/}}

\floatname{algorithm}{Algorithm}

\usepackage{algpseudocode}
\usepackage{mathtools}
\usepackage{bm}

\newtheorem{theorem}{Theorem}[section]
\newtheorem{lemma}[theorem]{Lemma}
\newtheorem{corollary}[theorem]{Corollary}
\newtheorem{proposition}[theorem]{Proposition}
\newtheorem{definition}[theorem]{Definition}

\numberwithin{equation}{section}

\newcommand{\be}{\begin{equation}}
\newcommand{\ee}{\end{equation}}

\newcommand{\bea}{\begin{eqnarray}}
\newcommand{\eea}{\end{eqnarray}}

\newcommand{\bee}{\begin{eqnarray*}}
\newcommand{\eee}{\end{eqnarray*}}

\begin{document}

\title{Multi-Dimensional Graph Fourier Transform on the Cartesian Product of Directed Graphs}

\author{
Mukesh Chandra Karmi,
\and
Nabin Kumar Sahu
\thanks{
Mukesh Chandra Karmi and Nabin Kumar Sahu are with the School of Technology, Dhirubhai Ambani University, Gandhinagar 382007, Gujarat, India 
(e-mail: 202321005@dau.ac.in; nabinkumar\_sahu@dau.ac.in)
}
}


\maketitle

\begin{abstract}
This paper develops multidimensional Graph Fourier Transforms (GFTs) for signals defined on the cartesian product of directed graphs. Such signals arise in numerous real-world applications, including video data, sensor time series, traffic networks, recommendation systems, and climate data. Unlike conventional GFTs, which provide one-dimensional and sometimes multivalued spectral representations, the proposed transforms yield multidimensional frequency representations that capture directional frequency characteristics along each factor graph. By employing the Hermitian Laplacian, Hermitian random walk Laplacian, and the algebraic structure of Cartesian product graphs, the proposed framework facilitates efficient spectral analysis, filtering, and comparative studies between SVD-based GFTs and Hermitian Laplacian-based GFTs for graph signals.
\end{abstract}

\section{Introduction}

Classical signal processing studies signals defined on regular domains such as time series, images, speech, and videos \cite{vetterli2014foundations,apolinario2014introduction}. Since these data structures are regular and uniformly organized, mathematical tools such as the Fourier Transform can easily be applied for frequency analysis \cite{mallat1999wavelet}. The Fourier Transform separates a signal into different frequency components and is widely used in applications such as filtering, compression, denoising, and signal reconstruction.

In many modern applications, data are defined on irregular structures where classical signal processing methods are not directly applicable. Examples include social, transportation, communication, biological, sensor, and recommendation networks, which are naturally modeled as graphs. When data values are assigned to graph vertices, they form graph signals. Graph Signal Processing (GSP) extends classical signal processing techniques to graph-structured data \cite{shuman2013emerging}. Important GSP tools include the Graph Fourier Transform, graph wavelets, windowed graph Fourier transform, and graph spectral filtering \cite{sandryhaila2013discrete,shuman2012windowed,hammond2011wavelets}. In many real-world systems, relationships between nodes are directional, leading to directed weighted graphs and directed graph signals.

This work studies signals defined on the Cartesian product of directed graphs, known as multidimensional directed graph signals. Such graph structures arise in applications like video processing, sensor networks, and recommendation systems. Although the conventional Graph Fourier Transform (GFT) is widely used for graph signal analysis, it converts signals into a one-dimensional spectrum and fails to preserve directional information from different graph dimensions. As a result, variations along different graph directions cannot be effectively represented using the traditional GFT.

Another challenge is that directed graph Laplacians can have complex eigenvalues and non-orthogonal eigenvectors, making spectral analysis more difficult \cite{chung1997spectral}. To overcome this issue, Cheng et al. \cite{cheng2023svd} proposed a Graph Fourier Transform for directed Cartesian product graphs based on the Singular Value Decomposition (SVD) of the Laplacian matrix, where singular values represent graph frequencies and singular vectors form the transform basis.

Motivated by this idea, this work proposes a Multi-Dimensional Graph Fourier Transform for Directed Graphs (Directed-MGFT) using the Hermitian Laplacian and Hermitian random walk Laplacian matrices. These matrices produce real eigenvalues and orthogonal eigenvectors, leading to a more stable and meaningful spectral representation. The proposed transform represents graph signals in a multi-dimensional frequency domain, where each dimension corresponds to a factor graph and captures directional frequency information. As a result, the method can better represent directional variations in graph signals than the traditional GFT. The proposed framework is also computationally efficient due to the properties of Cartesian product graphs \cite{sheikh2023multi}. In addition, multidimensional graph filtering methods are developed to analyze and process directional frequency components of graph signals. The framework can be applied to various multidimensional directed graph data applications.

The rest of the paper is organized as follows. Section~\ref{00} reviews the Graph Fourier Transform (GFT) for undirected and directed graphs. Section~\ref{01} discusses GFTs for Cartesian product graphs, including eigendecomposition-based and SVD-based methods. Sections~\ref{02} and \ref{03} present the proposed GFT frameworks based on the Hermitian random walk Laplacian and Hermitian Laplacian matrices, respectively, along with their spectral properties. Finally, Section~\ref{04} compares the proposed methods with the existing SVD-based GFT approach.

\subsection{Preliminaries}\label{00}
Graph Signal Processing (GSP) extends classical spectral methods to graph-structured data by replacing the Euclidean shift operator with a graph shift operator, typically the combinatorial or normalized Laplacian matrix \cite{bapat2010graphs,biggs1993algebraic,chung1997spectral}. For an undirected weighted graph $\mathcal{G}=(V,E)$ with $N=|V|$ vertices and Laplacian $L$, the matrix $L$ is real and symmetric, admitting the eigendecomposition
\begin{equation}
    L = U \Lambda U^{\top},
\end{equation}
where $U$ is an orthonormal matrix of eigenvectors and 
$\Lambda = \mathrm{diag}(\lambda_0,\ldots,\lambda_{N-1})$ contains non-negative eigenvalues ordered increasingly. The GFT \cite{ortega2017graph,MR3666581,sandryhaila2013discrete} of a signal $f \in \mathbb{R}^N$ is defined as
\begin{equation}
    \hat{f} = U^{\top} f,
\end{equation}
with inverse $f = U\hat{f}$. The eigenvalues serve as graph frequencies: small eigenvalues correspond to smooth variations across connected vertices, whereas large eigenvalues capture rapidly oscillating components. The orthogonality of $U$ guarantees Parseval’s identity and stable reconstruction.

GSP has mainly focused on undirected graphs, where the Laplacian matrix has real eigenvalues and orthogonal eigenvectors. However, many real-world networks are directed graphs, whose non-symmetric Laplacians may produce complex eigenvalues and non-orthogonal eigenvectors. Although the Jordan decomposition \(L=VJV^{-1}\) can define a graph transform, it may not preserve energy and can be numerically unstable.

To overcome the challenges of non-symmetric Laplacians, a few stable spectral methods for directed graphs have been proposed. One common approach uses the singular value decomposition (SVD) of the directed Laplacian \cite{MR4626054,cheng2023svd}:
\[
L=U\Sigma V^{\top},
\]
where \(\Sigma\) contains the singular values, and \(U\) and \(V\) are orthogonal matrices of left and right singular vectors. In this framework, the singular values act as generalized graph frequencies.

To obtain an orthogonal spectral representation, the directed Laplacian is represented into a symmetric matrix through the self-adjoint dilation
\[
    S(L) =
    \begin{bmatrix}
        0 & L \\
        L^{\top} & 0
    \end{bmatrix}
    \in \mathbb{R}^{2N \times 2N}.
\]
Since $S(L)$ is symmetric, it admits an orthogonal eigendecomposition of the form
\[
    S(L) =
    F
    \begin{bmatrix}
        \Sigma & 0 \\
        0 & -\Sigma
    \end{bmatrix}
    F^{\top},
    ~~ where~~
    F = \frac{1}{\sqrt{2}}
    \begin{bmatrix}
        U & U \\
        V & -V
    \end{bmatrix}.
\]
The matrix $F$ is orthogonal, which ensures numerical stability and energy preservation.

\begin{definition}\rm \cite{MR4626054}
The GFT for a directed graph is defined as the linear mapping 
$\mathcal{F} : \mathbb{R}^N \to \mathbb{R}^{2N}$ 
with inverse 
$\mathcal{F}^{-1} : \mathbb{R}^{2N} \to \mathbb{R}^{N}$ 
given by
\begin{equation}
\mathcal{F}(x)
=
F^{\top}
\begin{bmatrix}
x/\sqrt{2} \\
x/\sqrt{2}
\end{bmatrix}
=
\begin{bmatrix}
(U^{\top}+V^{\top})x/2 \\
(U^{\top}-V^{\top})x/2
\end{bmatrix}
=
\begin{bmatrix}
z_1 \\
z_2
\end{bmatrix},
\end{equation}
where $x \in \mathbb{R}^N$ is a graph signal and $z_1, z_2 \in \mathbb{R}^N$ are its spectral components.

The corresponding inverse transform is defined as
\begin{equation}
\mathcal{F}^{-1}
\begin{bmatrix}
z_1 \\
z_2
\end{bmatrix}
=
\frac{1}{2}
\left(
U(z_1+z_2) + V(z_1-z_2)
\right).
\end{equation}
\end{definition}

This approach provides a unitary and energy-preserving spectral transform for directed graphs. By embedding the non-symmetric Laplacian into a symmetric dilation, the method guarantees numerical stability and orthogonality while preserving the essential spectral characteristics of the original directed graph.

Besides directionality, computational efficiency is an important issue in graph signal processing. Spectral decomposition of an \(N \times N\) graph operator requires \(\mathcal{O}(N^3)\) computations, which is expensive for large networks. Although SVD-based methods improve stability for directed graphs, they increase the signal space from \(\mathbb{R}^{N}\) to \(\mathbb{R}^{2N}\), leading to higher computational cost and changes in the original graph structure. In addition, these methods are not suitable for directed graphs without self-loops or with multiple directed edges.

As an alternative framework, the Hermitian Laplacian approach works directly in the original signal space and avoids any increase in dimensionality. In this context, Santoshi \textit{et al.}\cite{furutani2019graph} proposed a graph Fourier transform for directed graphs based on the Hermitian Laplacian. Since the adjacency matrix $A$ of a directed graph is generally non-symmetric, an associated undirected graph $\mathcal{G}^{(s)} = (\mathcal{V} , E^{(s)})$ can be uniquely obtained by disregarding edge directions. Accordingly, we construct a symmetrized adjacency matrix $A^{(s)} = [w_{ij}^{(s)}]$, where
\begin{equation*}
w_{ij}^{(s)} = \frac{w_{ij} + w_{ji}}{2}.
\end{equation*}
Define a function $\gamma : V \times V \to U(1)$ that satisfies $\gamma(i,j) = \overline{\gamma(j,i)}$, where $U(1)$ denotes the unit circle in the complex plane. A common parametrization is given by
\begin{equation*}
\gamma_q(i,j) = e^{i 2\pi q (w_{ij} - w_{ji})},
\end{equation*}
with $q \in [0,1)$ serving as a rotation parameter.

The Hermitian Laplacian is defined as
\begin{equation} \label{q}
L_q = D - \Gamma_q \odot A^{(s)},
\end{equation}
where $D$ denotes the degree matrix corresponding to $\mathcal{G}^{(s)}$, $\Gamma_q$ is a Hermitian matrix with entries $[\Gamma_q]_{ij} = \gamma_q(i,j)$, and $\odot$ represents the Hadamard (element-wise) product. Since $\Gamma_q \odot A^{(s)}$ is Hermitian, it follows that $L_q$ is also Hermitian. Its normalized counterpart is given by
\begin{equation*}
L^{norm}_q := D^{-1/2} L_q D^{-1/2},
\end{equation*}
which likewise remains Hermitian.

In quantum physics, the Hermitian Laplacian is also known as the magnetic Laplacian \cite{MR1732772,dodziuk2003kato,berkolaiko2013nodal,fanuel2018magnetic}, as it describes the behavior of a charged particle on a graph under a magnetic field. In this setting, the parameter (q) represents the electric charge. The magnetic Laplacian has applications in directed graph visualization, community detection, and graph characterization.

Due to its Hermitian structure, $L_q$ admits spectral decomposition, 
$L_q = U \Lambda U^*,$
where $U = (u_0, \ldots, u_{N-1})$ is a unitary matrix of eigenvectors and $\Lambda = \mathrm{diag}(\lambda_0, \ldots, \lambda_{N-1})$ is the diagonal matrix of eigenvalues. 
\begin{definition}\rm \cite{furutani2019graph}
The graph Fourier transform associated with the Hermitian Laplacian is defined as the linear mapping $\mathcal{F}: \mathbb{R}^{N} \rightarrow \mathbb{C}^{N}$ given by
\begin{equation}
\hat{f} = \mathcal{F}(f) := U^* f.
\end{equation}
 The corresponding inverse graph Fourier transform is the mapping $\mathcal{F}^{-1} : \mathbb{C}^{N} \rightarrow \mathbb{R}^{N}$ defined by
\begin{equation}
f = \mathcal{F}^{-1}(\hat{f}) := U \hat{f}.
\end{equation}
\end{definition}

This formulation provides a unified spectral framework applicable to arbitrary directed graphs.

For strongly connected directed graphs, Deyun et al.~\cite{wei2024hermitian} introduced a Graph Fourier Transform based on the Hermitian random walk Laplacian, which preserves orthogonality, guarantees real eigenvalues, and provides stable spectral computation. Let \(P\) be the transition probability matrix and \(\Pi=\mathrm{diag}(\pi_1,\ldots,\pi_N)\) the stationary distribution matrix. The corresponding time-reversed transition matrix is defined as
\[
P^{*}=\Pi^{-1}P^{\top}\Pi.
\]

The additive reversible transition matrix is given by
\begin{equation*}
    \bar{P} = \frac{1}{2} \, \Pi (P + P^{*}),
\end{equation*}
which ensures reversibility but removes directional information.

To preserve edge direction while maintaining a Hermitian structure, a complex phase matrix $\Gamma_q$~\cite{furutani2019graph} is introduced. The Hermitian transition matrix is then defined as
\begin{equation*}
    \tilde{P} = \Gamma_q \odot \bar{P},
\end{equation*}
where $\odot$ denotes the Hadamard (element-wise) product and $\Gamma_q(i,j) = e^{i\theta_q(i,j)}$ encodes directional information through complex phases.

Using this transition operator, the Hermitian random walk Laplacians is defined as
\begin{equation}\label{HRWL}
    L^{q}_{\mathrm{rw}} = \Pi - \tilde{P},
\end{equation}
and the normalized HRWL matrix is 
\begin{equation*}
    L^{q}_{\mathrm{norm}} = I - \Pi^{-1/2} \tilde{P} \Pi^{1/2}.
\end{equation*}
Both operators are Hermitian; that is,
\begin{equation*}
    (L^{q}_{\mathrm{rw}})^{*} = L^{q}_{\mathrm{rw}},
\end{equation*}
and therefore admit a spectral decomposition
\begin{equation}
    L^{q}_{\mathrm{rw}} = V_q \Lambda_q V_q^{H},
\end{equation}
where $V_q$ is unitary containing the eigenvector in columns and $\Lambda_q = \mathrm{diag}(\lambda_{0;q}, \ldots, \lambda_{N-1;q})$ contains real, nonnegative eigenvalues.

\begin{definition}\rm \cite{wei2024hermitian}
The Hermitian Random Walk Graph Fourier Transform (HRWGFT) is the linear mapping $\mathcal{F}_q : \mathbb{R}^{N} \rightarrow \mathbb{C}^{N}$ defined by
\begin{equation}
    \hat{f} = \mathcal{F}_q(f) = V_q^{H} f,
\end{equation}
for any graph signal $f \in \mathbb{R}^{N}$. The $k$-th spectral component is
\[
\hat{f}(\lambda_{k;q}) = \sum_{n=1}^{N} f(n) \, v_{k;q}^{*}(n),
\quad k = 0, 1, \ldots, N-1.
\]

The inverse transform $\mathcal{F}_q^{-1} : \mathbb{C}^{N} \rightarrow \mathbb{R}^{N}$ is given by
\begin{equation}
    f = V_q \hat{f}.
\end{equation}
\end{definition}
Thus, the Hermitian random walk framework provides a stable, energy-preserving, and computationally efficient spectral representation for signals on directed graphs, while keeping the problem dimension unchanged.

\section{Multi-Dimensional Graph Fourier Transform on Cartesian Product of Graphs}\label{01}

Many real-world datasets, such as images, spatio-temporal data, and user-item interactions, naturally have multidimensional structures and can be modeled using Cartesian product graphs \cite{kurokawa2017multi,cheng2023svd,imrich2008topics}. In such graphs, each factor graph represents one data dimension, such as space or time. Traditional Graph Fourier Transforms are often inadequate because they either merge all frequencies into a single spectrum or analyze each dimension independently without capturing their interactions. To overcome this limitation, multidimensional Graph Fourier Transform methods for Cartesian product graphs have been developed \cite{sheikh2023multi,kurokawa2017multi}.

\subsection{Cartesian Product of Undirected Graphs and Spectral  Graph Fourier Transform}

Consider two undirected weighted graphs \(\mathcal{G}_1 = (\mathcal{V}_1, \mathcal{E}_1)\) and \(\mathcal{G}_2 = (\mathcal{V}_2, E_2)\) with \(|\mathcal{V}_1| = N_1\) and \(|\mathcal{V}_2| = N_2\), respectively. Let \(L_1\) and \(L_2\) be their combinatorial Laplacian matrices. The cartesian product graph is defined as \(\mathcal{G} = \mathcal{G}_1 \boxtimes  \mathcal{G}_2\) with vertex set \(\mathcal{V} = \mathcal{V}_1 \times \mathcal{V}_2\). An edge exists between vertices \((v_1, v_2)\) and \((\tilde{v}_1, \tilde{v}_2)\) if and only if either \((v_1, \tilde{v}_1) \in E_1\) with \(v_2 = \tilde{v}_2\), or \((v_2, \tilde{v}_2) \in E_2\) with \(v_1 = \tilde{v}_1\).

The Laplacian matrix of the cartesian product graph admits the Kronecker sum structure
\begin{equation}
    L_{\boxtimes} = L_{1} \oplus L_{2}=L_1 \otimes I_{N_2} + I_{N_1} \otimes L_2.
\end{equation}

Since \(L_1\) and \(L_2\) are real symmetric positive semidefinite matrices, they admit orthonormal eigendecompositions
\[
L_1 \chi_{1,i} = \lambda_{1,i} \chi_{1,i}, \qquad
L_2 \chi_{2,j} = \lambda_{2,j} \chi_{2,j},
\]
for \(i = 0, \dots, N_1-1\) and \(j = 0, \dots, N_2-1\), where the eigenvalues are arranged in non-decreasing order. The eigenpairs of \(L_{\boxtimes}\) are then given by
\begin{align*}
    \lambda_{i,j} &= \lambda_{1,i} + \lambda_{2,j}, \\
    \chi_{i,j} &= \chi_{1,i} \otimes \chi_{2,j},
\end{align*}
for \(i = 0, \dots, N_1-1\) and \(j = 0, \dots, N_2-1\).

Let \(f : V_1 \times V_2 \to \mathbb{R}\) be a real-valued graph signal on \(\mathcal{G}\). This signal can be represented as a matrix \(X \in \mathbb{R}^{N_2 \times N_1}\) or, equivalently, in vectorized form as \(x = \operatorname{vec}(X) \in \mathbb{R}^{N_1 N_2}\).

\begin{definition}\cite{kurokawa2017multi}\rm
    The GFT of the signal \(f\) with respect to the product Laplacian is the function \(\hat{f} : \sigma(L_1 \oplus L_2) \to \mathbb{R}\) defined by
    \begin{equation}
        \hat{f}(\lambda_{1,i} + \lambda_{2,j})
        = \sum_{k_1=0}^{N_1-1} \sum_{k_2=0}^{N_2-1}
        f(k_1, k_2) \, \overline{\chi_{1,i}(k_1)} \, \overline{\chi_{2,j}(k_2)},
    \end{equation}
    for \(i = 0, 1, \dots, N_1-1\) and \(j = 0, 1, \dots, N_2-1\).

    The corresponding inverse GFT is given by
    \begin{equation}
        f(k_1, k_2)
        = \sum_{i=0}^{N_1-1} \sum_{j=0}^{N_2-1}
        \hat{f}(\lambda_{1,i} + \lambda_{2,j}) \, 
        \chi_{1,i}(k_1) \, \chi_{2,j}(k_2).
    \end{equation}
\end{definition}

Although the spectrum can be viewed as a univariate function on the summed eigenvalues \(\sigma(L_{\boxtimes}) = \{\lambda_{1,i} + \lambda_{2,j}\}\), this representation is generally not injective. Different pairs \((\lambda_{1,i}, \lambda_{2,j})\) may produce the same sum, leading to potential loss of spectral information when eigenvalue overlaps occur.

To fully exploit the separability of the Cartesian product and preserve complete frequency information, it is preferable to adopt a bivariate (multi-dimensional) spectral representation.

\begin{definition}\cite{kurokawa2017multi}\rm
    The multi-dimensional Graph Fourier Transform \(\hat{f}\) is defined as the bivariate function
    \begin{equation}
        \hat{f}(\lambda_{1,i}, \lambda_{2,j})
        = \sum_{k_{1}=0}^{N_1-1} \sum_{k_{2}=0}^{N_2-1}
        f(k_1, k_2) \, \overline{\chi_{1,i}(k_1) \, \chi_{2,j}(k_2)},
    \end{equation}
    for \(i = 0, 1, \dots, N_1-1\) and \(j = 0, 1, \dots, N_2-1\). The inverse multi-dimensional Graph Fourier Transform is given by
    \begin{equation}
        f(k_1, k_2)
        = \sum_{i=0}^{N_1-1} \sum_{j=0}^{N_2-1}
        \hat{f}(\lambda_{1,i}, \lambda_{2,j}) \, 
        \chi_{1,i}(k_1) \, \chi_{2,j}(k_2).
    \end{equation}
\end{definition}

This bivariate formulation treats the frequency components of \(\mathcal{G}_1\) and \(\mathcal{G}_2\) independently. It enables more precise directional frequency analysis and supports efficient multi-dimensional filtering on Cartesian product graphs. Moreover, since the eigenvectors \(\{\chi_{1,i} \otimes \chi_{2,j}\}\) form an orthonormal basis of \(\mathbb{R}^{N_1 N_2}\), the Graph Fourier Transform is unitary and satisfies Parseval's identity:
\[
\langle f, g \rangle = \langle \hat{f}, \hat{g} \rangle.
\]

\subsection{Cartesian Product of Directed Graphs and the Spectral GFT using the SVD method}
\begin{figure}[htbp]
    \centering

    \begin{subfigure}{0.5\textwidth}
        \centering
        \includegraphics[width=\linewidth]{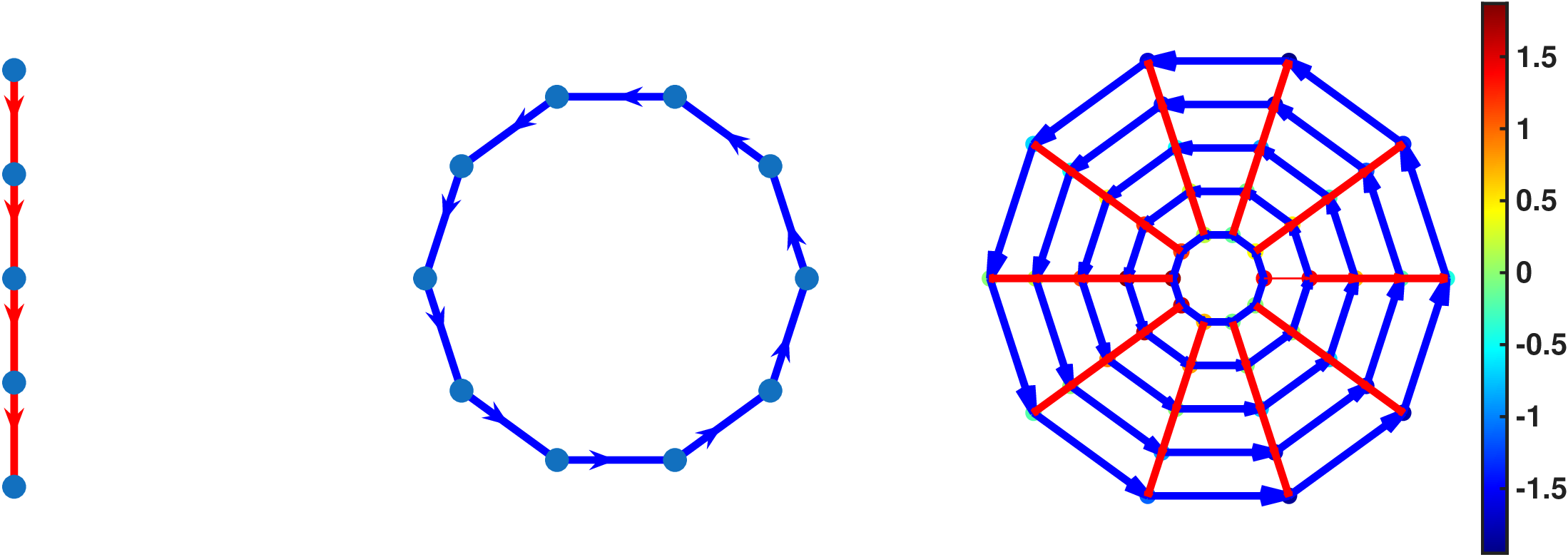}
        \caption{}
        \label{fig:G1G2}
    \end{subfigure}
    \caption{Directed line (left), cyclic directed (middle), Cartesian product (right)}
    \label{fig:product}
\end{figure}

The directed cartesian product graph is used to model multi-dimensional data with directional dependencies by combining simpler directed graphs. It enables unified analysis, efficient computation, and separable spectral processing across multiple coupled domains. Let $\mathcal{G}_1=(\mathcal{V}_1,\mathcal{E}_1)$ and $\mathcal{G}_2=(\mathcal{V}_2,\mathcal{E}_2)$ be two directed graphs with corresponding Laplacian matrices 
$L_1 \in \mathbb{R}^{N_1 \times N_1}$ and 
$L_2 \in \mathbb{R}^{N_2 \times N_2}$. 
The cartesian product graph $\mathcal{G} = \mathcal{G}_1 \boxtimes \mathcal{G}_2$ is defined on the vertex set $V_1 \times V_2$, and its Laplacian admits the Kronecker sum representation
\begin{equation}
\mathcal{L}_{\boxtimes}
=
L_1 \otimes I_{N_2}
+
I_{N_1} \otimes L_2,
\end{equation}
where $\otimes$ denotes the Kronecker product and $I_{N_\ell}$ represents the identity matrix of appropriate dimension. In contrast to the undirected case, the Laplacian matrices $L_1$ and $L_2$ associated with the directed graphs are generally non-symmetric and may also be non-normal. As a consequence, their eigenvalues may be complex and their corresponding eigenvectors may not form an orthogonal basis. 
Therefore, classical spectral analysis based on eigendecomposition is not directly applicable in this setting. Figure~\ref{fig:product} illustrates the cartesian product of two graphs $\mathcal{G}_{1}$ and $\mathcal{G}_{2}$. 
On this product graph, we consider a graph signal defined by $f(v_i,u_j) = \sin(i) + \cos(j),$ where $(v_i,u_j) \in \mathcal{V}_1 \times \mathcal{V}_2$ denotes a vertex of the Cartesian product graph.

To obtain a stable and well-conditioned spectral representation for directed graphs, Cheng et al. \cite{cheng2023svd} proposed a Graph Fourier Transform on the directed cartesian product graph based on the singular value decomposition (SVD) of the individual Laplacian matrices. Specifically, for \(\ell = 1,2\), the Laplacian matrices \(\mathcal{L}_\ell\) are decomposed as
\begin{equation}
\mathcal{L}_\ell = U_\ell \Sigma_\ell V_\ell^{\top},
\end{equation}
where \(\Sigma_\ell = \operatorname{diag}(\sigma_{\ell,0}, \sigma_{\ell,1}, \dots, \sigma_{\ell,N_\ell-1})\) contains the nonnegative singular values \(\sigma_{\ell,i} \geq 0\), and \(U_\ell\) and \(V_\ell\) are orthonormal matrices whose columns are the left and right singular vectors, respectively. Introducing the Kronecker-structured matrices
\[
U_{\otimes} = U_1 \otimes U_2, \qquad V_{\otimes} = V_1 \otimes V_2,
\]
the Laplacian of the product graph admits the following singular value decomposition:
\begin{equation}
\mathcal{L}_{\boxtimes} = (U_1 \otimes U_2)(\Sigma_1 \oplus \Sigma_2)(V_1 \otimes V_2)^{\top},
\end{equation}
where the Kronecker sum of the singular value matrices is defined as
\[
\Sigma_1 \oplus \Sigma_2 = \operatorname{diag}\bigl(\sigma_{1,i} + \sigma_{2,j}\bigr)_{\substack{i=0,\dots,N_1-1 \\ j=0,\dots,N_2-1}}.
\]

Using the Kronecker-structured singular value decomposition of the product Laplacian, Cheng et al.~\cite{cheng2023svd} defined the Graph Fourier Transform on the directed cartesian product graph $\mathcal{G} = \mathcal{G}_1 \boxtimes \mathcal{G}_2$ with $N = N_1 N_2$ vertices.

\begin{definition}[\cite{cheng2023svd}]\rm
The Graph Fourier Transform $\mathcal{F}_{\otimes} : \mathbb{R}^{N} \to \mathbb{R}^{2N}$ and its inverse $\mathcal{F}_{\otimes}^{-1} : \mathbb{R}^{2N} \to \mathbb{R}^{N}$ are defined as follows. The forward transform is given by
\[
\mathcal{F}_{\otimes}(x) = \frac{1}{2}
\begin{bmatrix}
(U_{\otimes} + V_{\otimes})^{\top} x \\[2pt]
(U_{\otimes} - V_{\otimes})^{\top} x
\end{bmatrix}
= \begin{bmatrix}
z_1 \\ z_2
\end{bmatrix},
\]
where $z_1, z_2 \in \mathbb{R}^{N}$ represent the spectral components of $x$.

The inverse transform is defined as
\[
\mathcal{F}_{\otimes}^{-1}
\begin{bmatrix}
z_1 \\ z_2
\end{bmatrix}
= \frac{1}{2} \Bigl( U_{\otimes}(z_1 + z_2) + V_{\otimes}(z_1 - z_2) \Bigr).
\]
\end{definition}

This formulation extends multi-dimensional spectral analysis to directed networks in a stable and efficient manner. By exploiting the Kronecker structure of the factor graphs, the computational complexity of spectral decomposition is reduced from $\mathcal{O}((N_1 N_2)^3)$ to $\mathcal{O}(N_1^3 + N_2^3)$. Furthermore, the method preserves the directional information inherent in the original graph structure.

This paper introduces a unified Graph Fourier Transform for directed Cartesian product graphs based on the Hermitian random walk Laplacian and Hermitian Laplacian matrices. Using the Kronecker sum structure \(L_{\boxtimes}=L_1\oplus L_2\), the proposed method avoids the dimensional expansion of SVD-based approaches and provides a stable, separable spectral basis that preserves directional information. The transform also satisfies additive eigenvalue properties, Parseval’s identity, and exact signal reconstruction, making it efficient for large-scale directed graph analysis.

\section{Graph Fourier Transform on Directed Cartesian Product Graphs using HRWL}\label{02}
In this section, we present the Graph Fourier Transform on the Cartesian product of directed graphs based on the Hermitian random walk Laplacian. Let \(\mathcal{G}_1\) and \(\mathcal{G}_2\) be two strongly connected directed graphs with \(N_1\) and \(N_2\) vertices, respectively. Let \(A_1 \in \mathbb{R}^{N_1 \times N_1}\) and \(A_2 \in \mathbb{R}^{N_2 \times N_2}\) be the adjacency matrices of \(\mathcal{G}_1\) and \(\mathcal{G}_2\), respectively.

The adjacency matrix of the Cartesian product graph \(\mathcal{G} = \mathcal{G}_1 \boxtimes \mathcal{G}_2\) is given by the Kronecker sum
\begin{equation}
A_{\boxtimes} = A_1 \oplus A_2 = A_1 \otimes I_{N_2} + I_{N_1} \otimes A_2,
\end{equation}
where \(\otimes\) denotes the Kronecker product. 

Similarly, the out-degree matrix of \(\mathcal{G}\) satisfies
\begin{equation}
D_{\boxtimes}^{\mathrm{out}} = D_1^{\mathrm{out}} \oplus D_2^{\mathrm{out}} 
= D_1^{\mathrm{out}} \otimes I_{N_2} + I_{N_1} \otimes D_2^{\mathrm{out}}.
\end{equation}

Consequently, the out-degree Laplacian matrix of the product graph takes the form
\begin{equation}
L_{\boxtimes} = L_1 \oplus L_2 = L_1 \otimes I_{N_2} + I_{N_1} \otimes L_2,
\end{equation}
where \(L_i = D_i^{\mathrm{out}} - A_i\) for \(i=1,2\). This structure highlights the separable nature of operators on Cartesian product graphs.

A graph signal on \(\mathcal{G}\) assigns a scalar value to each vertex pair \((v_1,v_2)\in V_1\times V_2\). The signal can be represented as a matrix \(X\in\mathbb{R}^{N_2\times N_1}\) or equivalently as a vector \(x=\operatorname{vec}(X)\in\mathbb{R}^{N_1N_2}\) using the vectorization operator, allowing efficient Kronecker-based computations.

Let $ L_{{rw}^{1}}^{q}$ and $ L_{{rw}^{2}}^{q}$ denote the Hermitian random walk Laplacian matrices associated with $\mathcal{G}_{1}$ and $\mathcal{G}_{2}$, respectively which from equation \ref{HRWL}. 
Since these matrices are Hermitian and positive semi-definite \cite{wei2024hermitian}, their eigenvalues are real and nonnegative, and their eigenvectors form orthonormal bases. Denote the eigenvalues and eigenvectors of $ L_{{rw}^{1}}^{q}$ by 
$\{\mu_{1,i}, \phi_{1,i}\}_{i=0}^{N_{1}-1}$ and those of $ L_{{rw}^{2}}^{q}$ by $\{\mu_{2,j}, \phi_{2,j}\}_{j=0}^{N_{2}-1}$. The Hermitian random walk Laplacian of the product graph $\mathcal{L}_{rw}^{q}$ is defined by the Kronecker sum

\begin{equation}
\mathcal{L}_{rw}^{q}
= L_{{rw}^{1}}^{q} \oplus L_{{rw}^{2}}^{q}
=L_{{rw}^{1}}^{q} \otimes I_{N_{2}}
+
I_{N_{1}} \otimes  L_{{rw}^{2}}^{q},
\end{equation}
and the normalized Hermitian random walk Laplacian is 
\begin{equation*}
    \mathcal{L}_{norm}^{q}=\Pi^{\frac{-1}{2}}\mathcal{L}_{rw}^{q}\Pi^{\frac{-1}{2}}.
\end{equation*}
The spectral decomposition follows directly from the separable structure, which is

\begin{align}
\mathcal{L}_{rw}^{q}
&=\sum_{i=0}^{N_{1}-1}
\sum_{j=0}^{N_{2}-1}
(\mu_{1,i} + \mu_{2,j})
(\phi_{1,i} \otimes \phi_{2,j})
(\phi_{1,i} \otimes \phi_{2,j})^{*}.
\end{align}

\begin{definition}\rm
Let $f \in \mathbb{R}^{N}$ be a graph signal defined on the directed Cartesian product graph, where $N = N_1 N_2$. The Graph Fourier Transform of $f$ with respect to the Hermitian random walk Laplacian $L_{{rw}}^q$ is the mapping $\hat{f}: \sigma(L_{{rw}^{1}}^q \oplus L_{{rw}^{2}}^q) \rightarrow \mathbb{C}$ defined by
\begin{equation}
\hat{f}(\mu_{1,i} + \mu_{2,j}) = 
\sum_{k_1=0}^{N_1-1} \sum_{k_2=0}^{N_2-1} 
f(k_1, k_2) \, 
\overline{\phi_{1,i}(k_1)} \, 
\overline{\phi_{2,j}(k_2)},
\end{equation}
for $i = 0, 1, \ldots, N_1-1$ and $j = 0, 1, \ldots, N_2-1$, where $\mu_{1,i}$ and $\phi_{1,i}$ denote the eigenvalues and eigenvectors of $L_{{rw}^{1}}^q$, respectively, and $\mu_{2,j}$ and $\phi_{2,j}$ denote those of $L_{{rw}^{2}}^q$.

The inverse transform reconstructs the original signal as
\begin{equation}
f(k_1, k_2) = 
\sum_{i=0}^{N_1-1} \sum_{j=0}^{N_2-1} 
\hat{f}(\mu_{1,i} + \mu_{2,j}) \, 
\phi_{1,i}(k_1) \, 
\phi_{2,j}(k_2),
\end{equation}
for $k_1 = 0, 1, \ldots, N_1-1$ and $k_2 = 0, 1, \ldots, N_2-1$.
\end{definition}

Although the spectrum can be written as a one-dimensional function of the eigenvalue sums \(\sigma(L_{rw}^{q})=\{\mu_{1,i}+\mu_{2,j}\}\), different eigenvalue pairs may produce the same sum, leading to loss of spectral information. Therefore, a two-dimensional spectral representation is more appropriate for preserving the separable frequency information of the Cartesian product graph.

\begin{definition}\rm
    A two-dimensional Graph Fourier Transform of a signal \(f \in \mathbb{R}^{N_1N_2}\) defined on the Cartesian product of two directed graphs \(\mathcal{G}_1 \boxtimes \mathcal{G}_2\) is given by
    \[
    \hat{f} : \sigma(L_{rw}^{1,q}) \times \sigma(L_{rw}^{2,q}) \to \mathbb{C},
    \]
    where
    \begin{align*}
        \hat{f}(\mu_{1,i}, \mu_{2,j}) 
        &= \sum_{k_1=0}^{N_1-1} \sum_{k_2=0}^{N_2-1} f(k_1, k_2) \, 
           \overline{\phi_{1,i}(k_1) \, \phi_{2,j}(k_2)}
    \end{align*}
    for \(i = 0, 1, \dots, N_1-1\) and \(j = 0, 1, \dots, N_2-1\).

    The inverse transform is
    \begin{align*}
        f(k_1, k_2) 
        &= \sum_{i=0}^{N_1-1} \sum_{j=0}^{N_2-1} \hat{f}(\mu_{1,i}, \mu_{2,j}) \, 
           \phi_{1,i}(k_1) \, \phi_{2,j}(k_2)
    \end{align*}
    for \(k_1 = 0, 1, \dots, N_1-1\) and \(k_2 = 0, 1, \dots, N_2-1\).
\end{definition}

This framework offers a structured and separable spectral representation for signals defined on directed cartesian product graphs. It is consistent with unitary spectral decomposition and satisfies Parseval's relation. Specifically, for any graph signal \(f \in \mathbb{R}^{N_1 N_2}\),
\[
\|f\|^2 = \|\hat{f}\|^2,
\]
where \(\|\hat{f}\|^2 = \sum_{i=1}^{N_1} \sum_{j=1}^{N_2} |\hat{f}(\mu_{1,i}, \mu_{2,j})|^2\) denotes the energy of the signal in the spectral domain.

\begin{figure}[h]
    \centering
    \includegraphics[width=\linewidth]{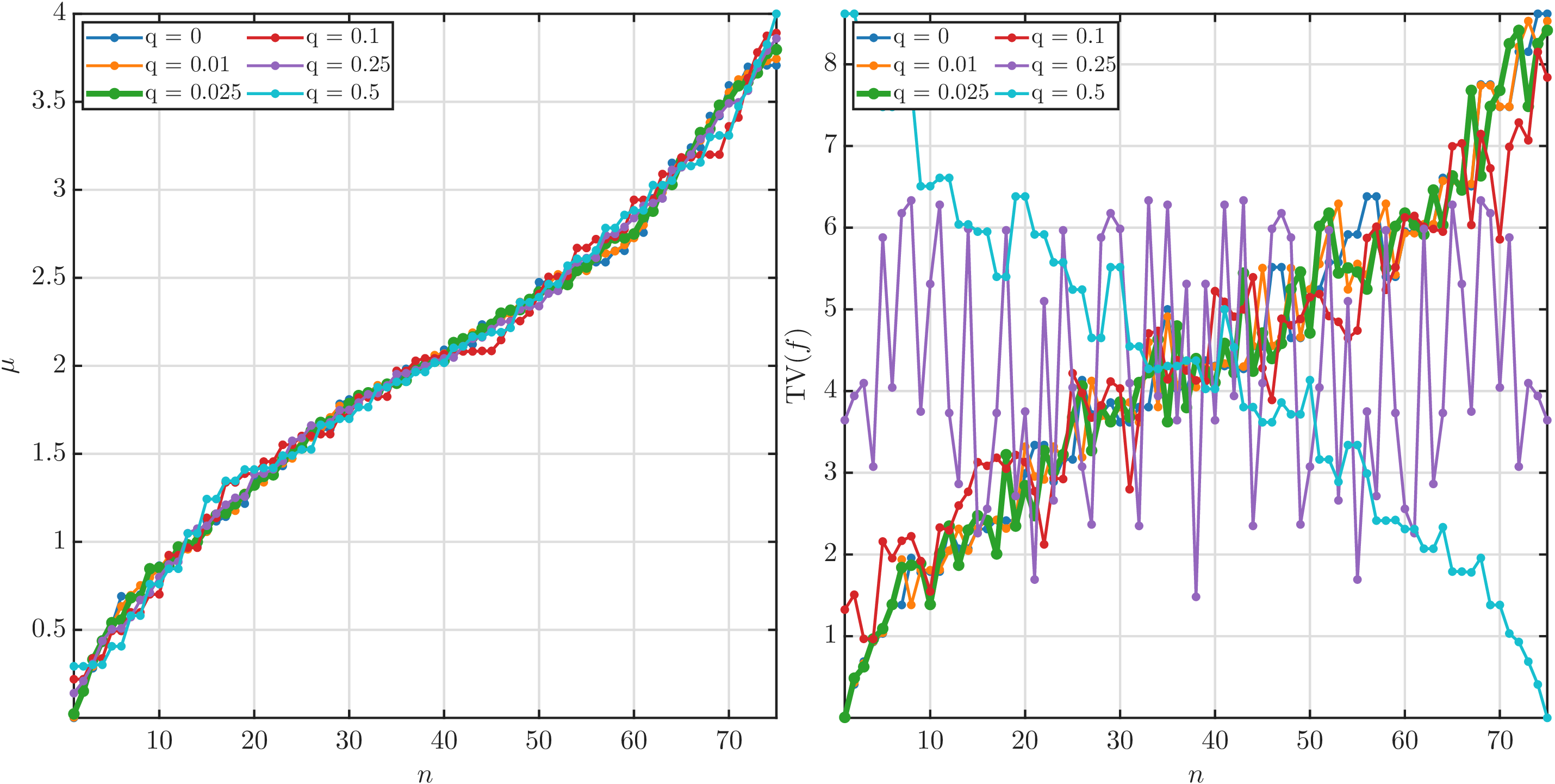}
    \caption{Spectrum of the Hermitian random walk Laplacian (left) and total variation (right) of the cartesian product graph.}
    \label{fig:placeholder0}
\end{figure}

The total variation of a graph signal \(f \in \mathbb{C}^{N}\) is defined as
\[
TV(f)=\sum_{(x,y)\in\mathcal{E}} |f(x)-f(y)|^2,
\]
where \(\mathcal{E}\) is the edge set of the Cartesian product graph. Low total variation indicates a smooth signal with similar values on neighboring vertices, while high variation represents rapid changes across the graph. Hence, total variation measures graph signal smoothness. Figure~\ref{fig:placeholder0} illustrates the eigenvalue spectrum and total variation of the eigenvectors of the Hermitian random walk Laplacian \(\mathcal{L}_{rw}^{q}\) for a Cartesian product graph with \(75\) vertices.
.

Compared with the conventional GFT, the proposed two-dimensional Graph Fourier Transform provides several advantages for product graph signals, including directional frequency analysis, better handling of eigenvalue multiplicities, and lower computational complexity.

\vspace{0.2cm}
\textbf{Multi-Dimensional Graph signal Filter:}\\
Inspired by the classical convolution theorem, we extend the convolution operation to signals on directed Cartesian product graphs using the proposed Hermitian Random Walk Laplacian Graph Fourier Transform framework.

For two arbitrary signals, \(f\) and \(g\), on a directed cartesian product graph, their convolution is formally defined as:
\begin{align}
(f * g)(n_1,n_2)
&= \sum_{k_1=0}^{N_1-1} \sum_{k_2=0}^{N_2-1}
\widehat{f}(\mu_{1,k_1},\mu_{2,k_2})
\widehat{g}(\mu_{1,k_1},\mu_{2,k_2})
\nonumber \\[0.2cm]
&\quad \times
\phi_{1,k_1}(n_1)\phi_{2,k_2}(n_2).
\end{align}
where \(\widehat{f}\) and \(\widehat{g}\) represent the two-dimensional graph spectra of \(f\) and \(g\), respectively.

Given an input signal \(f_{\mathrm{in}}\) and a spectral filter \(g\), the graph filtering process is defined as the convolution between \(f_{\mathrm{in}}\) and \(g\). Let us define the diagonal spectral filtering matrix as:
\begin{equation}
    \widehat{G} = \operatorname{diag} \left( \widehat{g}(\mu_{1,k_1},\mu_{2,k_2}) \right).
\end{equation}
The filtering operation can then be expressed in matrix form as:
\begin{equation}
    \widehat{f}_{\mathrm{out}} = \Phi_q^{H} \, \widehat{G} \, \Phi_q \, f_{\mathrm{in}},
\end{equation}
which is equivalently represented in the spectral domain as:
\begin{equation}
    \widehat{f}_{\mathrm{out}}(\mu_{1,k_1},\mu_{2,k_2}) = \widehat{g}(\mu_{1,k_1},\mu_{2,k_2}) \, \widehat{f}_{\mathrm{in}}(\mu_{1,k_1},\mu_{2,k_2}),
\end{equation}
where \(\widehat{f}_{\mathrm{in}}\) denotes the two-dimensional spectrum of \(f_{\mathrm{in}}\) obtained through the proposed $2D$ graph Fourier transform.

When a one-dimensional graph spectral filter is applied to \(f_{\mathrm{in}}\), the resulting output signal \(f_{\mathrm{out}}\) has the following spectral representation:
\[
\widehat{f}_{\mathrm{out}}(\mu_{1,k_1},\mu_{2,k_2}) = g(\mu_{1,k_1} + \mu_{2,k_2}) \, \widehat{f}_{\mathrm{in}}(\mu_{1,k_1},\mu_{2,k_2}),
\]
where \(g: \mathbb{R}_{\geq 0} \rightarrow \mathbb{C}\) is a one-dimensional spectral kernel. In this scenario, the filtering response depends solely on the sum of the spectral frequency components \(\mu_{1,k_1} + \mu_{2,k_2}\).

Alternatively, two separate one-dimensional spectral filters, each applied along one of the graph dimensions, may be used. The resulting output spectrum is:
\[
\widehat{f}_{\mathrm{out}}(\mu_{1,k_1},\mu_{2,k_2}) = g_1(\mu_{1,k_1}) \, g_2(\mu_{2,k_2}) \, \widehat{f}_{\mathrm{in}}(\mu_{1,k_1},\mu_{2,k_2}),
\]
where \(g_1, g_2: \mathbb{R}_{\geq 0} \rightarrow \mathbb{C}\) are the one-dimensional spectral kernels associated with each factor graph.

However, these approaches provide limited spectral flexibility since they do not fully capture the joint spectral interactions between the two graph frequency domains.

If the filter function can be expressed as an \(M\)-th order polynomial, it may be written as:
\[
\hat{g}(\mu_{1,k_{1}}) = g_0 + g_1 \mu_{1,k_{1}} + g_2 \mu_{1,k_{1}}^{2} + \cdots + g_{M-1} \mu_{1,k_{1}}^{M-1},
\]
and similarly:
\[
\hat{g}(\mu_{2,k_{2}}) = g_0 + g_1 \mu_{2,k_{2}} + g_2 \mu_{2,k_{2}}^{2} + \cdots + g_{M-1} \mu_{2,k_{2}}^{M-1}.
\]

These expressions can be concisely rewritten as:
\[
\hat{g}(\mu_{1,k_{1}}) = \sum_{m=0}^{M-1} g_m \, \mu_{1,k_{1}}^{m}, \qquad
\hat{g}(\mu_{2,k_{2}}) = \sum_{m=0}^{M-1} g_m \, \mu_{2,k_{2}}^{m}.
\]

Since the basis matrix \(\Phi_q=\phi_{1,q}\otimes\phi_{2,q}\) of the HRWLGFT is generally complex-valued, the filtered signal may also be complex, and in practice only its real part is retained. Filtering is performed in the graph spectral domain using spectral filters \(\widehat{g}\), which preserve desired frequency components while removing unwanted ones.

\begin{algorithm}[t]
\footnotesize
\caption{Algorithm to Implement the Multi-Dimensional GFT using HRWGFT}
\label{alg:mdg_filter}
\begin{algorithmic}

\STATE \textbf{Input:} Directed graphs $\mathcal{G}_1,\mathcal{G}_2$, adjacency matrices $A_1,A_2$, out-degree matrices $D_{1}^{\mathrm{out}}, D_{2}^{\mathrm{out}}$, input graph signal $X$, rotation parameter $q$, and spectral filter $\widehat{g}$.

\vspace{0.1cm}

\STATE \textbf{Steps:}

\STATE \hspace{0.5cm} \textbf{1)} Vectorize the input signal
\[
f_{\mathrm{in}}=\operatorname{vec}(X)
\]

\STATE \hspace{0.5cm} \textbf{2)} Construct transition probability matrices
\[
P_1=(D_1^{out})^{-1}A_1,
\qquad
P_2=(D_2^{out})^{-1}A_2
\]

\STATE \hspace{0.5cm} \textbf{3)} Compute stationary distributions
\[
\pi_1^TP_1=\pi_1^T,
\qquad
\pi_2^TP_2=\pi_2^T
\]

\STATE \hspace{0.5cm} \textbf{4)} Form the stationary distribution matrices
\[
\Pi_1=\operatorname{diag}(\pi_1),
\qquad
\Pi_2=\operatorname{diag}(\pi_2)
\]

\STATE \hspace{0.5cm} \textbf{5)} Compute time-reversed transition matrices
\[
P_1^{*}=\Pi_1^{-1}P_1^T\Pi_1,
\qquad
P_2^{*}=\Pi_2^{-1}P_2^T\Pi_2
\]

\STATE \hspace{0.5cm} \textbf{6)} Construct additive reversible transition matrices
\[
\bar{P}_1=\frac12\Pi_1(P_1+P_1^{*}),
\qquad
\bar{P}_2=\frac12\Pi_2(P_2+P_2^{*})
\]

\STATE \hspace{0.5cm} \textbf{7)} Construct Hermitian transition matrices
\[
\widetilde{P}_1=\Gamma_{q,1}\odot \bar{P}_1,
\qquad
\widetilde{P}_2=\Gamma_{q,2}\odot \bar{P}_2
\]

\STATE \hspace{0.5cm} \textbf{8)} Construct Hermitian Random Walk Laplacians
\[
L_{rw}^{1,q}=\Pi_1-\widetilde{P}_1,
\qquad
L_{rw}^{2,q}=\Pi_2-\widetilde{P}_2
\]

\STATE \hspace{0.5cm} \textbf{9)} Construct Cartesian product HRWL
\[
\mathcal{L}_{rw}^{q}
=
L_{rw}^{1,q}\oplus L_{rw}^{2,q}
\]

\STATE \hspace{0.5cm} \textbf{10)} Compute eigendecompositions
\[
L_{rw}^{1,q}=V_1\Lambda_1V_1^H,
\qquad
L_{rw}^{2,q}=V_2\Lambda_2V_2^H
\]

\STATE \hspace{0.5cm} \textbf{11)} Construct product graph eigenvector matrix
\[
\Phi_q=V_1\otimes V_2
\]

\STATE \hspace{0.5cm} \textbf{12)} Compute the Multi-Dimensional HRWGFT
\[
\widehat{f}_{\mathrm{in}}
=
\Phi_q^Hf_{\mathrm{in}}
\]

\STATE \hspace{0.5cm} \textbf{13)} Construct the spectral filtering matrix
\[
\widehat{G}
=
\operatorname{diag}
\left(
\widehat{g}(\mu_{1,k_1},\mu_{2,k_2})
\right)
\]

\STATE \hspace{0.5cm} \textbf{14)} Apply graph spectral filtering
\[
\widehat{f}_{\mathrm{out}}
=
\widehat{G}\widehat{f}_{\mathrm{in}}
\]

\STATE \hspace{0.5cm} \textbf{15)} Reconstruct the filtered signal
\[
f_{\mathrm{out}}
=
\Phi_q\widehat{f}_{\mathrm{out}}
\]

\STATE \hspace{0.5cm} \textbf{16)} Reshape the reconstructed signal
\[
X_{\mathrm{out}}
=
\operatorname{vec}^{-1}(f_{\mathrm{out}})
\]

\vspace{0.1cm}

\STATE \textbf{Output:} Filtered graph signal $X_{\mathrm{out}}$

\end{algorithmic}
\end{algorithm}

Let \(L_{rw}^{q}\) and \(L_{norm}^{q}\) denote the Hermitian random walk Laplacian and Hermitian normalized Laplacian of a Cartesian product directed graph, respectively. The parameter \(q\) captures edge directionality using complex phase factors while preserving the Hermitian structure, ensuring a well-defined spectral analysis.

The following key spectral properties of these operators were established by Deyun and Yuan \cite{wei2024hermitian}:

\begin{lemma}[\cite{wei2024hermitian}]\rm \label{rotation}
    For any rotation parameter \(q \in \mathbb{C}\), the Hermitian random walk Laplacian \(L_{rw}^{q}\) is positive semi-definite.
\end{lemma}

This property guarantees that for every vector \(x \in \mathbb{C}^{N}\),
\[
x^{H} L_{rw}^{q} x \geq 0,
\]
which implies that all eigenvalues of \(L_{rw}^{q}\) are real and nonnegative. Consequently, a stable spectral decomposition exists, making the construction of graph Fourier transforms on directed graphs feasible.

\begin{lemma}[\cite{wei2024hermitian}]\rm \label{eigenvalue}
    For any rotation parameter \(q\), the eigenvalues of the Hermitian normalized Laplacian \(L_{norm}^{q}\) lie in the interval \([0, 2]\).
\end{lemma}

This spectral bound is particularly important in spectral graph theory, as it enables the design of stable spectral filters and supports numerical robustness in graph signal processing applications.

\begin{lemma}[\cite{wei2024hermitian}] \rm
    For any rotation parameter \(q\) and any graph signal \(f\), the following inequality holds:
    \[
    \langle f, L_{rw}^{q} f \rangle \leq \langle f, L_{rw} f \rangle.
    \]
\end{lemma}

\begin{lemma}[\cite{schacke2004kronecker}]\label{semidefinite}\rm
    If \(A\) and \(B\) are positive semi-definite matrices, then their Kronecker product \(A \otimes B\) is also positive semi-definite.
\end{lemma}
We next examine the spectral properties of 
$\mathcal{L}_{rw}^{q}$ and $\mathcal{L}_{norm}^{q}$. 
A well-defined graph Laplacian should admit a complete set of orthonormal eigenvectors that form a Fourier-type basis, while also providing a meaningful notion of graph signal smoothness. We first show that 
$\mathcal{L}_{rw}^{q}$ is positive semi-definite, which guarantees that all of its eigenvalues are nonnegative.

\begin{proposition}\rm
    For any rotation parameter \(q\), the Hermitian random walk Laplacian \(\mathcal{L}_{rw}^{q}\) of the cartesian product graph is positive semi-definite.
\end{proposition}

\begin{proof}
    From the definition of the Hermitian random walk Laplacian on the Cartesian product graph, we have
    \[
    \mathcal{L}_{rw}^{q} 
    = L_{rw^{1}}^{q} \otimes I_{N_2} + I_{N_1} \otimes L_{rw^{2}}^{q},
    \]
    where \(L_{rw^{1}}^{q}\) and \(L_{rw^{2}}^{q}\) are the Hermitian random walk Laplacians of the two factor graphs \(\mathcal{G}_1\) and \(\mathcal{G}_2\), respectively.

    By Lemma \ref{rotation}, both \(L_{rw^{1}}^{q}\) and \(L_{rw^{2}}^{q}\) are positive semi-definite. Since the identity matrices \(I_{N_1}\) and \(I_{N_2}\) are also positive semi-definite, it follows from Lemma \ref{semidefinite} that the Kronecker products \(L_{rw^{1}}^{q} \otimes I_{N_2}\) and \(I_{N_1} \otimes L_{rw^{2}}^{q}\) are positive semi-definite. Moreover, the sum of two positive semi-definite matrices is positive semi-definite. Therefore, \(\mathcal{L}_{rw}^{q}\) is positive semi-definite.

    \smallskip
    The corresponding normalized Hermitian Laplacian \(\mathcal{L}_{norm}^{q}\) is also positive semi-definite. To see this, consider any vector \(f \in \mathbb{C}^{N}\). Then,
    \begin{align*}
        f^{H} \mathcal{L}_{norm}^{q} f 
        &= f^{H} \Pi^{-\frac{1}{2}} \mathcal{L}_{rw}^{q} \Pi^{-\frac{1}{2}} f \\
        &= \bar{f}^{H} \mathcal{L}_{rw}^{q} \bar{f} \geq 0,
    \end{align*}
    where \(\bar{f} = \Pi^{-\frac{1}{2}} f\) and \(\Pi\) is the appropriate diagonal degree matrix of the product graph. Since \(\mathcal{L}_{rw}^{q}\) is positive semi-definite, the quadratic form \(\bar{f}^{H} \mathcal{L}_{rw}^{q} \bar{f}\) is nonnegative for all \(\bar{f}\). Hence, \(\mathcal{L}_{norm}^{q}\) is positive semi-definite.
\end{proof}
\begin{proposition}\rm
    For any rotation parameter \(q\), the eigenvalues of the normalized Hermitian Laplacian \(\mathcal{L}_{\mathrm{norm}}^{q}\) of the cartesian product graph lie in the interval \([0,4]\).
\end{proposition}

\begin{proof}
    We aim to show that the largest eigenvalue satisfies
    \[
    \lambda_{\max}(\mathcal{L}_{\mathrm{norm}}^{q}) 
    = \max_{f \neq 0} \frac{f^{H} \mathcal{L}_{\mathrm{norm}}^{q} f}{f^{H} f} \leq 4.
    \]

    Let \(f = u \otimes v\), where \(u \in \mathbb{C}^{N_1}\) and \(v \in \mathbb{C}^{N_2}\). Then
    \[
    f^{H} f = (u \otimes v)^{H} (u \otimes v) = (u^{H} u)(v^{H} v) = \|u\|^2 \|v\|^2.
    \]

    Since the normalized Hermitian Laplacian of the product graph admits the decomposition
    \[
    \mathcal{L}_{\mathrm{norm}}^{q} 
    = \mathcal{L}_{\mathrm{norm},1}^{q} \otimes I_{N_2} + I_{N_1} \otimes \mathcal{L}_{\mathrm{norm},2}^{q},
    \]
    we have
    \begin{align}
f^{H} \mathcal{L}_{\mathrm{norm}}^{q} f
&= (u \otimes v)^{H}
\Bigl(
\mathcal{L}_{\mathrm{norm},1}^{q} \otimes I_{N_2}
+ I_{N_1} \otimes \mathcal{L}_{\mathrm{norm},2}^{q}
\Bigr)
\nonumber \\[0.2cm]
&\quad \times (u \otimes v)
\nonumber \\[0.2cm]
&= (u^{H} \mathcal{L}_{\mathrm{norm},1}^{q} u)\|v\|^2
+ (v^{H} \mathcal{L}_{\mathrm{norm},2}^{q} v)\|u\|^2.
\end{align}

    Therefore,
    \begin{align*}
        \frac{f^{H} \mathcal{L}_{\mathrm{norm}}^{q} f}{f^{H} f}
        &= \frac{(u^{H} \mathcal{L}_{\mathrm{norm},1}^{q} u) \|v\|^2 
           + (v^{H} \mathcal{L}_{\mathrm{norm},2}^{q} v) \|u\|^2}
           {\|u\|^2 \|v\|^2} \\
        &= \frac{u^{H} \mathcal{L}_{\mathrm{norm},1}^{q} u}{\|u\|^2} 
           + \frac{v^{H} \mathcal{L}_{\mathrm{norm},2}^{q} v}{\|v\|^2}.
    \end{align*}

    Taking the supremum over all nonzero \(f\) (equivalently, over all nonzero \(u\) and \(v\)) yields
    \[
    \lambda_{\max}(\mathcal{L}_{\mathrm{norm}}^{q}) 
    = \max_{u \neq 0} \frac{u^{H} \mathcal{L}_{\mathrm{norm},1}^{q} u}{\|u\|^2} 
    + \max_{v \neq 0} \frac{v^{H} \mathcal{L}_{\mathrm{norm},2}^{q} v}{\|v\|^2}.
    \]

    By Lemma \ref{eigenvalue}, the eigenvalues of \(\mathcal{L}_{\mathrm{norm},1}^{q}\) and \(\mathcal{L}_{\mathrm{norm},2}^{q}\) are bounded above by \(2\). Hence,
    \[
    \lambda_{\max}(\mathcal{L}_{\mathrm{norm}}^{q}) \leq 2 + 2 = 4.
    \]

    It is well known that the smallest eigenvalue of any normalized Laplacian is \(0\). Therefore, all eigenvalues of \(\mathcal{L}_{\mathrm{norm}}^{q}\) lie in the interval \([0,4]\).
\end{proof}

\subsection{Illustrative Example}
Consider two directed graphs $G_{1}$ and $G_{2}$ having $10$ and $20$ vertices, respectively. A graph signal defined on the cartesian product graph $G_{1} \boxtimes G_{2}$ is given by
\[
f(k_{1}, k_{2}) = \sin\!\left(\frac{2\pi k_{1}k_{2}}{12}\right),
\quad k_{1}=1,2,\ldots,10,\; k_{2}=1,2,\ldots,20.
\]

\begin{figure}[h]
    \centering
    \includegraphics[width=1\linewidth]{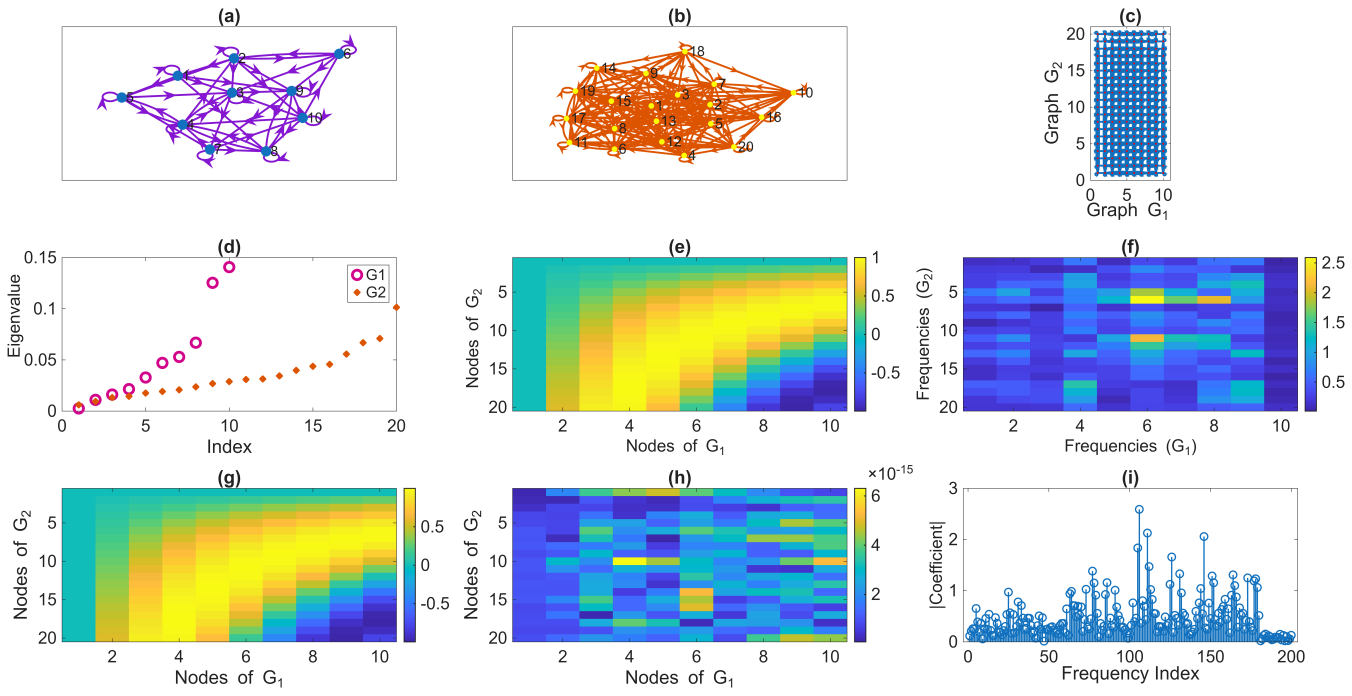}
   \caption{Graph Fourier Transform on the cartesian product graph: (a) Graph $G_{1}$, (b) Graph $G_{2}$, (c) Cartesian product graph $G_{1} \boxtimes G_{2}$, (d) Eigenspectrum of the HRWL, (e) Graph signal, (f) GFT coefficients, (g) Reconstructed signal, (h) Reconstruction error, and (i) Spectral energy distribution.}
    \label{fig:placeholder00}
\end{figure}

For the Hermitian random walk Laplacian, the parameter is chosen as $q = 0.25$. After applying the GFT and reconstructing the signal using the inverse GFT, the reconstruction error is found to be of the order of $10^{-15}$. This demonstrates the high numerical accuracy of the proposed method, as shown in Figure~\ref{fig:placeholder00}.

\section{Graph Fourier Transform for the Cartesian Product of Directed Graphs Based on the Hermitian Laplacian}\label{03}

In this section, we develop a Graph Fourier Transform for Cartesian product directed graphs using the Hermitian Laplacian, applicable to arbitrary directed graphs. Let \(\mathcal{G}=\mathcal{G}_1\boxtimes\mathcal{G}_2\), where \(\mathcal{G}_1\) and \(\mathcal{G}_2\) are directed graphs with adjacency matrices \(A_1\) and \(A_2\). Since directed graph matrices are generally non-symmetric, the graphs are first converted into undirected versions by ignoring edge directions. The symmetrized adjacency matrix is defined as
\[
w_{ij}^{(s)}=\frac{w_{ij}+w_{ji}}{2}.
\]

Next, we introduce a phase function \(\gamma: V \times V \to U(1)\) that satisfies the Hermitian symmetry condition \(\gamma(i,j) = \overline{\gamma(j,i)}\), where \(U(1)\) denotes the complex unit circle. A standard choice for this phase function is
\begin{equation}\label{eq:gamma}
    \gamma_q(i,j) = \exp\!\big(i 2\pi q (w_{ij} - w_{ji})\big),
\end{equation}
where \(q \in [0,1)\) is a tunable rotation parameter. By construction, the associated phase matrix \(\Gamma_q = [\gamma_q(i,j)]\) is Hermitian.

The Hermitian Laplacian for each graph \(\mathcal{G}_k\) (\(k \in \{1,2\}\)) is then defined as
\begin{equation}\label{eq:Lk}
    L_q^{(k)} = D_k - \Gamma_q^{(k)} \odot A_k^{(s)},
\end{equation}
where \(\odot\) denotes the Hadamard (element-wise) product.

For the directed cartesian product graph \(\mathcal{G} = \mathcal{G}_1 \boxtimes \mathcal{G}_2\), both the symmetrized adjacency matrix and the phase matrix exhibit a Kronecker-sum structure:
\begin{align}
    A_{\boxtimes}^{(s)} &= A_1^{(s)} \otimes I_{N_2} + I_{N_1} \otimes A_2^{(s)}, \\
    \Gamma_{\boxtimes}^{q} &= \Gamma_q^{(1)} \otimes I_{N_2} + I_{N_1} \otimes \Gamma_q^{(2)}.
\end{align}
Consequently, the Hermitian Laplacian of the product graph takes the form
\begin{equation}\label{eq:L_box}
    L_{\boxtimes}^{q} = D_{\boxtimes} - \Gamma_{\boxtimes}^{q} \odot A_{\boxtimes}^{(s)}.
\end{equation}
Due to the separability inherent in the cartesian product, this expression simplifies to the Kronecker sum of the individual Hermitian Laplacians:
\begin{equation}\label{eq:cartesian}
    L_{\boxtimes}^{q} = L_q^{(1)} \otimes I_{N_2} + I_{N_1} \otimes L_q^{(2)}.
\end{equation}

Santoshi \textit{et al.}~\cite{furutani2019graph} demonstrated that the Hermitian Laplacian \(L_q\) has real and nonnegative eigenvalues, implying that it is positive semidefinite. We now prove that the Hermitian Laplacian of the cartesian product graph, \(L_{\boxtimes}^{q}\), is also positive semidefinite.
\begin{proposition}\rm
For any \(q \in [0,1)\), the Hermitian Laplacian \(L_{\boxtimes}^{q}\) of the directed Cartesian product graph is positive semidefinite.
\end{proposition}

\begin{proof}
By the separability of the cartesian product (see \eqref{eq:cartesian}), we have
\[
L_{\boxtimes}^{q} = L_q^{(1)} \otimes I_{N_2} + I_{N_1} \otimes L_q^{(2)},
\]
where both \(L_q^{(1)}\) and \(L_q^{(2)}\) are positive semidefinite Hermitian Laplacians of the graphs $\mathcal{G}_{1}$ and $\mathcal{G}_{2}$, respectively and \(I_{N_1}\), \(I_{N_2}\) are identity matrices. Since the Kronecker product of a positive semidefinite matrix with an identity matrix remains positive semidefinite (by Lemma~\ref{semidefinite}), and the sum of positive semidefinite matrices is positive semidefinite, it follows that \(L_{\boxtimes}^{q}\) is also positive semidefinite.
\end{proof}

A graph signal on the cartesian product graph \(\mathcal{G}\) assigns a real scalar value to each vertex \((v_1, v_2) \in V_1 \times V_2\). This signal can be represented as a matrix \(X \in \mathbb{R}^{N_2  \times N_1}\), which can be vectorized as \(x = \operatorname{vec}(X) \in \mathbb{R}^{N_1 N_2}\). This matrix-vector representation is particularly useful because it naturally preserves the Kronecker product structure of the product graph.

Santoshi \textit{et al.}~\cite{furutani2019graph} established a Kato-type inequality relating the standard Laplacian \(L\) and the Hermitian Laplacian \(L_q\) on directed graphs. This inequality shows that the quadratic form of the magnitude signal \(|x|\) under \(L\) is bounded above by the real part of the quadratic form of \(x\) under \(L_q\).

\begin{lemma}[\cite{furutani2019graph}]\label{kato_base}\rm
For any signal \(x \in \mathbb{C}^N\), the following inequality holds:
\begin{equation}
\langle |x|, L |x| \rangle \leq \operatorname{Re}\big( \langle x, L_q x \rangle \big),
\end{equation}
where \(|x| \in \mathbb{R}^N\) is the vector whose entries are the absolute values of the components of \(x\), i.e., \(|x|_i = |x(i)|\), and \(L\) denotes the standard (combinatorial) graph Laplacian.
\end{lemma}

Extending the previous result, we establish a Kato-type inequality for directed cartesian product graphs using the Kronecker sum structure of the Hermitian Laplacian. This allows us to compare $L_{\boxtimes}^{q}$ and $L_{\boxtimes}$, particularly in terms of their smallest eigenvalues.

\begin{proposition}\label{prop_kato_product}\rm
For any signal $x \in \mathbb{C}^{N_1 N_2}$, the following inequality holds:
\begin{equation}
\langle |x|, L_{\boxtimes} |x| \rangle \leq \operatorname{Re}\big( \langle x, L_{\boxtimes}^{q} x \rangle \big),
\end{equation}
where $L_{\boxtimes} = L_1 \otimes I_{N_2} + I_{N_1} \otimes L_2$ and 
$L_{\boxtimes}^{q} = L_q^{(1)} \otimes I_{N_2} + I_{N_1} \otimes L_q^{(2)}$.
\end{proposition}

\begin{proof}
Using the Kronecker sum representation of the Laplacian, we write
\begin{align}\label{inequal}
\langle |x|, L_{\boxtimes} |x| \rangle 
&= \langle |x|, (L_1 \otimes I_{N_2} + I_{N_1} \otimes L_2) |x| \rangle \nonumber \\
&= \langle |x|, (L_1 \otimes I_{N_2}) |x| \rangle 
+ \langle |x|, (I_{N_1} \otimes L_2) |x| \rangle.
\end{align}

We analyze each term separately. Partition the vector $x$ into blocks $\{x_{:,i}\}_{i=1}^{N_2}$, where each $x_{:,i} \in \mathbb{C}^{N_1}$. Then,
\begin{equation}\label{0}
\langle |x|, (L_1 \otimes I_{N_2}) |x| \rangle 
= \sum_{i=1}^{N_1} \langle |x_{i,:}|, L_1 |x_{i,:}| \rangle.
\end{equation}

From Lemma~\ref{kato_base} we have
\begin{equation}
\langle |x_{i,:}|, L_1 |x_{i,:}| \rangle 
\leq \operatorname{Re} \big( \langle x_{i,:}, L_q^{(1)} x_{i,:} \rangle \big).
\end{equation}

Summing over $i = 1, \ldots, N_1$ yields
\begin{align*}
\sum_{i=1}^{N_1} \langle |x_{i,:}|, L_1 |x_{i,:}| \rangle
&\leq \operatorname{Re} \sum_{i=1}^{N_1} \langle x_{i,:}, L_q^{(1)} x_{i,:} \rangle \nonumber \\
&= \operatorname{Re} \big( \langle x, (L_q^{(1)} \otimes I_{N_2}) x \rangle \big).
\end{align*}

Similarly, by partitioning $x$ along the other dimension into blocks $\{x_{:,j}\}_{j=1}^{N_2}$ with $x_{:,j} \in \mathbb{C}^{N_2}$, we obtain
\begin{equation}\label{2}
\langle |x|, (I_{N_1} \otimes L_2) |x| \rangle
\leq \operatorname{Re} \big( \langle x, (I_{N_1} \otimes L_q^{(2)}) x \rangle \big).
\end{equation}

Combining \eqref{0} and \eqref{2} with \eqref{inequal} yields
\begin{align*}
\langle |x|, L_{\boxtimes} |x| \rangle
&\leq \operatorname{Re} \big( \langle x, (L_q^{(1)} \otimes I_{N_2} + I_{N_1} \otimes L_q^{(2)}) x \rangle \big) \nonumber \\
&= \operatorname{Re} \big( \langle x, L_{\boxtimes}^{q} x \rangle \big).
\end{align*}

Thus, the require inequality holds. This completes the proof.
\end{proof}
\subsection{Hermitian Laplacian Spectrum on Directed Product Graphs}

The Hermitian Laplacian \(L_{\boxtimes}^{q}\) of the directed cartesian product graph \(\mathcal{G} = \mathcal{G}_1 \boxtimes \mathcal{G}_2\) admits the following Kronecker sum structure:
\begin{equation}\label{eq:L_box_kron}
    L_{\boxtimes}^{q} = L_{q}^{(1)} \otimes I_{N_2} + I_{N_1} \otimes L_{q}^{(2)},
\end{equation}
where \(L_q^{(1)}\) and \(L_q^{(2)}\) are the Hermitian Laplacians of the component graphs \(\mathcal{G}_1\) and \(\mathcal{G}_2\), respectively. Since both \(L_q^{(1)}\) and \(L_q^{(2)}\) are Hermitian, they admit unitary eigendecompositions $L_{q}^{(1)} = U_1 \Lambda_1 U_1^{*},~ L_{q}^{(2)} = U_2 \Lambda_2 U_2^{*},$ where \(U_1\) and \(U_2\) are unitary matrices whose columns are the eigenvectors of \(L_q^{(1)}\) and \(L_q^{(2)}\), respectively, and \(\Lambda_1 = \operatorname{diag}(\lambda_{1,0}, \dots, \lambda_{1,N_1-1})\) and \(\Lambda_2 = \operatorname{diag}(\lambda_{2,0}, \dots, \lambda_{2,N_2-1})\) are diagonal matrices containing their real nonnegative eigenvalues.

Due to the Kronecker sum structure, the eigendecomposition of \(L_{\boxtimes}^{q}\) is given by
\begin{equation}\label{eq:eig_Lbox}
    L_{\boxtimes}^{q} = (U_1 \otimes U_2) \, (\Lambda_1 \oplus \Lambda_2) \, (U_1 \otimes U_2)^{*},
\end{equation}
where \(\oplus\) denotes the Kronecker sum of the diagonal matrices:
\begin{equation}
    \Lambda_1 \oplus \Lambda_2 = \operatorname{diag}\bigl(\lambda_{1,i} + \lambda_{2,j}\bigr)_{\substack{0 \leq i \leq N_1-1 \\ 0 \leq j \leq N_2-1}}.
\end{equation}

The columns of the unitary matrix \(U = U_1 \otimes U_2\) are formed by all possible Kronecker products of the individual eigenvectors \(u_{1,i}\) and \(u_{2,j}\). Consequently, the eigenvalues of \(L_{\boxtimes}^{q}\) consist of all pairwise sums \(\lambda_{1,i} + \lambda_{2,j}\) for \(i = 0, \dots, N_1-1\) and \(j = 0, \dots, N_2-1\). This separable eigendecomposition gives an orthonormal Fourier basis for the cartesian product graph, which is used to define the Graph Fourier Transform. 

The smallest eigenvalue of the Hermitian Laplacian matrix $L_{\boxtimes}^{q}$ can be characterized via the Rayleigh quotient as
\begin{align}
    \lambda_{00} = \inf \left\{ \frac{\langle f, L_{\boxtimes}^{q} f \rangle}{\langle f, f \rangle} \; \Bigg| \; \langle f, f \rangle \neq 0 \right\}.
\end{align}

From the above Proposition~\ref{prop_kato_product}, we obtain the following corollary.

\begin{corollary}\rm
    For any admissible $q$, the smallest eigenvalues of the symmetrized Laplacian $L_{\boxtimes}^{(s)}$ and the Hermitian Laplacian $L_{\boxtimes}^{q}$ satisfy the inequality
    \begin{align*}
        0 = \lambda_{00}^{(s)} \leq \lambda_{00},
    \end{align*}
    where $\lambda_{00}^{(s)}$ denotes the smallest eigenvalue of $L_{\boxtimes}^{(s)}$. Consequently, the Hermitian Laplacian $L_{\boxtimes}^{q}$ possesses non-negative real eigenvalues.
\end{corollary}
Next, we examine the smoothness of the eigenvectors of \(L_{\boxtimes}^{q}\) by employing the notion of total variation. For a graph signal \(f \in \mathbb{C}^{N}\) defined on a graph \(G\), the total variation is defined as
\[
TV(f)
=
\sum_{(u,v)\in \mathcal{E}}
|f(u)-f(v)|^2,
\]
where \(u=(u_{1},u_{2})\) and \(v=(v_{1},v_{2})\) are the nodes. A low total variation indicates that neighboring vertices possess similar signal values, whereas a high total variation reflects significant signal changes across adjacent vertices. Thus, total variation serves as a useful indicator of signal smoothness on the graph.  

\begin{figure}[h]
    \centering
    \includegraphics[width=\linewidth]{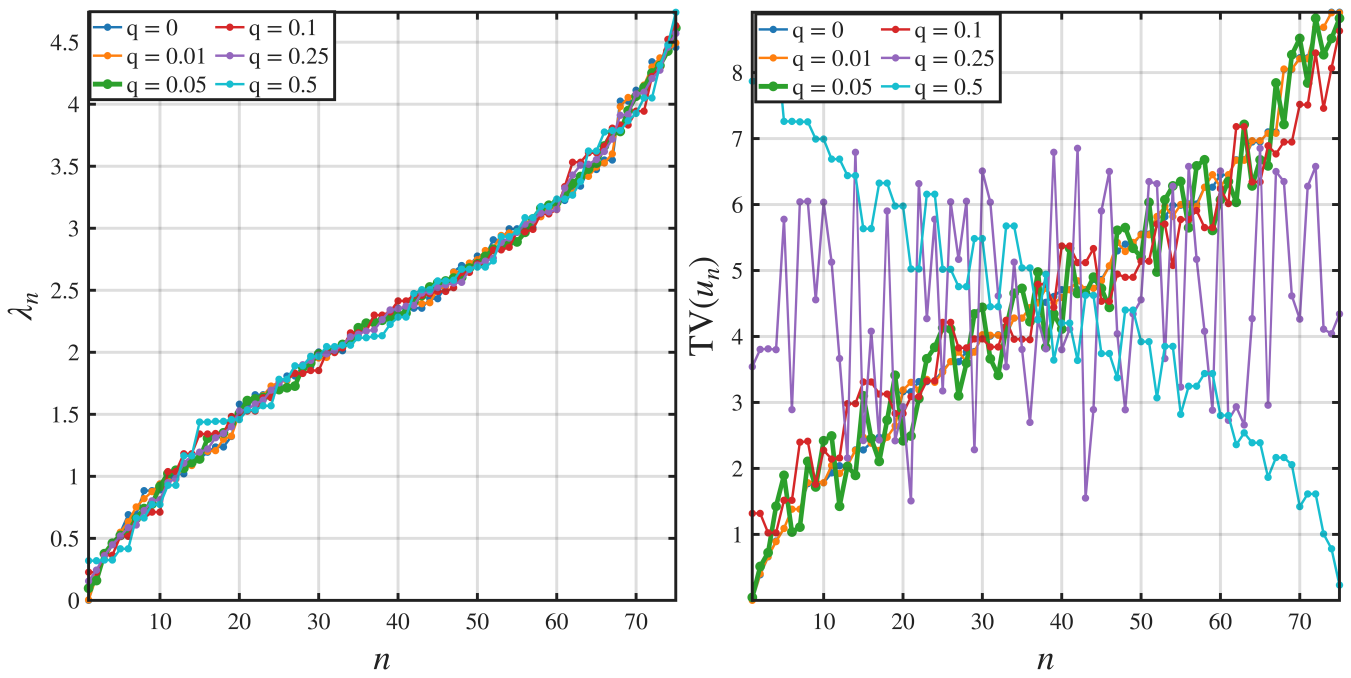}
    \caption{Spectrum of the Hermitian Laplacian (left) and total variation of eigenvectors (right) of the cartesian product graph.}
    \label{fig:placeholder12}
\end{figure}

Figure~\ref{fig:placeholder12} shows the eigenvalue spectra and total variations of the eigenvectors of the Hermitian Laplacian \(L_{\boxtimes}^{q}\) for a directed cartesian product graph with \(75\) nodes. The results show that for smaller values of \(q\), the Hermitian Laplacian preserves the frequency ordering and keeps the smallest eigenvalue close to zero. As \(q\) increases, the imaginary component becomes stronger, causing the smallest eigenvalue to move away from zero.

\subsection*{Choice of \(q\)}

The rotation parameter \(q\) plays a fundamental role in determining the spectral properties of the graph Fourier transform. Furutani \textit{et al.}~\cite{furutani2019graph} established that the admissible range of \(q\) is given by \(0 \leq q \leq q_{\max}\), where
\[
q_{\max} = \frac{\cos^{-1}\!\left(1-\dfrac{2\varepsilon}{d}\right)}{2\pi}.
\]
Here, \(d = \frac{2|E|}{N}\) denotes the average degree of the graph and \(\varepsilon\) represents the tolerance associated with the smallest eigenvalue of the Hermitian Laplacian.

Motivated by this result, we extend the selection criterion of \(q\) to Cartesian products of directed graphs. Let \(L_{\boxtimes}^{q}\) denote the Hermitian Laplacian of the Cartesian product graph \(G = G_1 \boxtimes G_2\), and let
\[
\lambda_{00} = \lambda_{1,0} + \lambda_{2,0}
\]
be its smallest eigenvalue, which satisfies \(0 \leq \lambda_{00} \leq \varepsilon\). Furthermore, let
\[
\lambda_{ij}^{(s)} = \lambda_{1,i}^{(s)} + \lambda_{2,j}^{(s)}
\]
be the eigenvalues of the symmetrized Laplacian \(L_{\boxtimes}^{(s)}\) of \(G\), with corresponding eigenvectors
\[
u_{1,i}^{(s)} \otimes u_{2,j}^{(s)}.
\]

By eigenvalue perturbation theory~\cite{ngo2005approach}, for sufficiently small values of \(q\), the eigenvalues \(\lambda_{ij} = \lambda_{1,i} + \lambda_{2,j}\) of \(L_{\boxtimes}^{q}\) satisfy
\[
\lambda_{ij} \approx \lambda_{ij}^{(s)} + \left\langle u_{ij}^{(s)}, \Delta_q \, u_{ij}^{(s)} \right\rangle,
\]
where \(\Delta_q = L_{\boxtimes}^{q} - L_{\boxtimes}^{(s)}\). In particular, for the smallest eigenvalue \(\lambda_{00} = \lambda_{1,0} + \lambda_{2,0}\), we have the estimates
\[
\lambda_{1,0} \leq \frac{d_1}{2} \bigl(1 - \cos(2\pi q)\bigr), \qquad
\lambda_{2,0} \leq \frac{d_2}{2} \bigl(1 - \cos(2\pi q)\bigr),
\]
where
\[
d_1 = \frac{2|E_1|}{N_1}, \qquad d_2 = \frac{2|E_2|}{N_2}
\]
denote the average degrees of the directed graphs \(G_1\) and \(G_2\), respectively. Combining these bounds yields
\[
\lambda_{00} \leq \frac{d_1 + d_2}{2} \bigl(1 - \cos(2\pi q)\bigr).
\]

Imposing the tolerance condition \(\lambda_{00} \leq \varepsilon\) gives
\[
\frac{d_1 + d_2}{2} \bigl(1 - \cos(2\pi q)\bigr) \leq \varepsilon.
\]
Solving for \(q\) with \(q > 0\), we obtain
\[
0 \leq q \leq \frac{\cos^{-1}\!\left(1 - \dfrac{2\varepsilon}{d_1 + d_2}\right)}{2\pi}.
\]

Hence, the admissible range of \(q\) depends only on the sum of the average degrees of the factor graphs and the tolerance \(\varepsilon\) associated with the smallest eigenvalue of the cartesian product Hermitian Laplacian. For a product of \(k\) directed graphs, the same reasoning leads to
\[
0 \leq q \leq \frac{\cos^{-1}\!\left(1 - \dfrac{2\varepsilon}{\sum_{i=1}^{k} d_i}\right)}{2\pi}.
\]

This extension preserves the simplicity of the original criterion while adapting it to the cartesian product structure.

Let \(f \in \mathbb{R}^{N_1 N_2}\) be a real-valued graph signal on the cartesian product graph \(\mathcal{G}\). This signal can be expressed as a function \(f(k_1, k_2)\) indexed by \(k_1 = 0, 1, \dots, N_1-1\) and \(k_2 = 0, 1, \dots, N_2-1\).

\begin{definition}\rm
The Graph Fourier Transform  $\hat{f}:\sigma(L_{q}^{1} + L_{q}^{2}) \rightarrow \mathbb{C}$ is defined as
\begin{equation}\label{eq:GFT}
    \hat{f}(\lambda_{1,i} + \lambda_{2,j})
    = \sum_{k_1=0}^{N_1-1} \sum_{k_2=0}^{N_2-1}
    f(k_1, k_2) \, \overline{u_{1,i}(k_1)} \, \overline{u_{2,j}(k_2)},
\end{equation}
for \(i = 0, 1, \dots, N_1-1\) and \(j = 0, 1, \dots, N_2-1\), where \(u_{1,i}\) and \(u_{2,j}\) are the eigenvectors of \(L_q^{(1)}\) and \(L_q^{(2)}\) corresponding to the eigenvalues \(\lambda_{1,i}\) and \(\lambda_{2,j}\), respectively.

The inverse Graph Fourier Transform is given by
\begin{equation}\label{eq:IGFT}
    f(k_1, k_2)
    = \sum_{i=0}^{N_1-1} \sum_{j=0}^{N_2-1}
    \hat{f}(\lambda_{1,i} + \lambda_{2,j}) \,
    u_{1,i}(k_1) \, u_{2,j}(k_2).
\end{equation}
\end{definition}

This definition takes advantage of the separability of the cartesian product, allowing the forward and inverse transforms to be computed efficiently using the Fourier bases of the individual graphs \(\mathcal{G}_1\) and \(\mathcal{G}_2\).

The eigenvalues of \(L_{\boxtimes}^{q}\) are of the form \(\lambda_{k_1,k_2} = \lambda_{k_1}^{(1)} + \lambda_{k_2}^{(2)}\). Hence, the Fourier spectrum can be represented as a function over the set of these summed eigenvalues:
\[
\sigma(L_{\boxtimes}^{q}) = \bigl\{ \lambda_{k_1}^{(1)} + \lambda_{k_2}^{(2)} \ \big|\  k_1 = 0,\dots,N_1-1;\ k_2=0,\dots,N_2-1 \bigr\}.
\]
In this representation, we may denote \(\hat{f}(\lambda_{k_1}^{(1)} + \lambda_{k_2}^{(2)}) = \hat{f}(k_1, k_2)\). However, since the mapping \((\lambda_{k_1}^{(1)}, \lambda_{k_2}^{(2)}) \mapsto \lambda_{k_1}^{(1)} + \lambda_{k_2}^{(2)}\) is not necessarily one-to-one, different frequency pairs \((k_1, k_2)\) may correspond to the same summed eigenvalue. This overlap can lead to a loss of spectral resolution when eigenvalues coincide.

To retain full spectral resolution and better exploit the product structure, it is more natural to adopt a bivariate (multi-dimensional) representation.

\begin{definition}\rm \label{definition}
We define the multi-dimensional Graph Fourier Transform of a signal \(f\) on the cartesian product graph as the bivariate function 
\[
\hat{f}(\lambda_{1,i}, \lambda_{2,j}) = \langle f, \, u_{1,i} \otimes u_{2,j} \rangle,
\]
explicitly given by
\begin{equation}
    \hat{f}(\lambda_{1,i}, \lambda_{2,j})
    = \sum_{k_1=0}^{N_1-1} \sum_{k_2=0}^{N_2-1}
    f(k_1, k_2) \, \overline{u_{1,i}(k_1)} \, \overline{u_{2,j}(k_2)},
\end{equation}
where \(\lambda_{1,i}\) and \(\lambda_{2,j}\) are eigenvalues of \(L_q^{(1)}\) and \(L_q^{(2)}\), and \(u_{1,i}\), \(u_{2,j}\) are the corresponding eigenvectors.

The inverse transform is then
\begin{equation}
    f(k_1, k_2) = \sum_{i=0}^{N_1-1} \sum_{j=0}^{N_2-1}
    \hat{f}(\lambda_{1,i}, \lambda_{2,j}) \, 
    u_{1,i}(k_1) \, u_{2,j}(k_2).
\end{equation}
\end{definition}

This bivariate approach considers the frequencies from the two graphs $\mathcal{G}_{1}$ and $\mathcal{G}_{2}$ separately. As a result, it offers a clearer and more meaningful representation of the spectral content for multi-dimensional graph signals. The orthogonality of \( U \) ensures that definition~\ref{definition} yields a Graph Fourier Transform obeying Parseval's identity. That is, for any graph signal \( f \in \mathbb{R}^N \), we have \( \langle f, f \rangle = \langle \hat{f}, \hat{f} \rangle \) with \( \hat{f} = U^\top f \). Hence, the GFT constitutes an isometry, preserving signal energy identically in both the vertex and spectral representations.
The two-dimensional Graph Fourier Transform (2-D GFT) admits a compact matrix representation in terms of successive matrix multiplications along the two graph dimensions. Let $F=(f(i_1,i_2))_{i_1,i_2}$
denote the matrix form of a graph signal in the vertex domain, and let $\widehat{F}
=
\left(
\widehat{f}
\left(
\lambda_{1,k_1},
\lambda_{2,k_2}
\right)
\right)_{k_1,k_2}$
represent its corresponding spectral-domain representation. Then, the 2-D GFT of \(f\) can be written as
\begin{equation}
\widehat{F}
=
U_1^{H} F U_2,
\end{equation}
where \(U_n\in\mathbb{C}^{N_n\times N_n}\) is the unitary matrix whose \((i,k)\)-th entry is given by the eigenvector component \(u_{n,k}(i)\), for \(n=1,2\). Here, the superscript \((\cdot)^H\) denotes the Hermitian transpose. This formulation simultaneously projects the graph signal onto the spectral bases associated with the two factor graphs. Consequently, the inverse 2-D GFT is obtained as
\begin{equation}
F
=
U_1 \widehat{F} U_2^{H},
\end{equation}
which reconstructs the original graph signal from its two-dimensional spectral coefficients.

\textbf{Illustrative Example.}
Consider two random directed graphs \(G_{1}\) and \(G_{2}\) with \(10\) and \(20\) vertices, respectively. A graph signal on the Cartesian product graph \(G_{1}\boxtimes G_{2}\) is defined as
\[
f(k_{1},k_{2}) 
= 
\sin\!\left(\frac{2\pi k_{1}k_{2}}{12}\right).
\]
For the fractional order \(q=0.25\), reconstruction using the HLGFT and its inverse yields an error of approximately \(10^{-15}\), demonstrating the high numerical accuracy and perfect reconstruction property of the proposed transform.

\begin{figure}[h]
    \centering
    \includegraphics[width=1\linewidth]{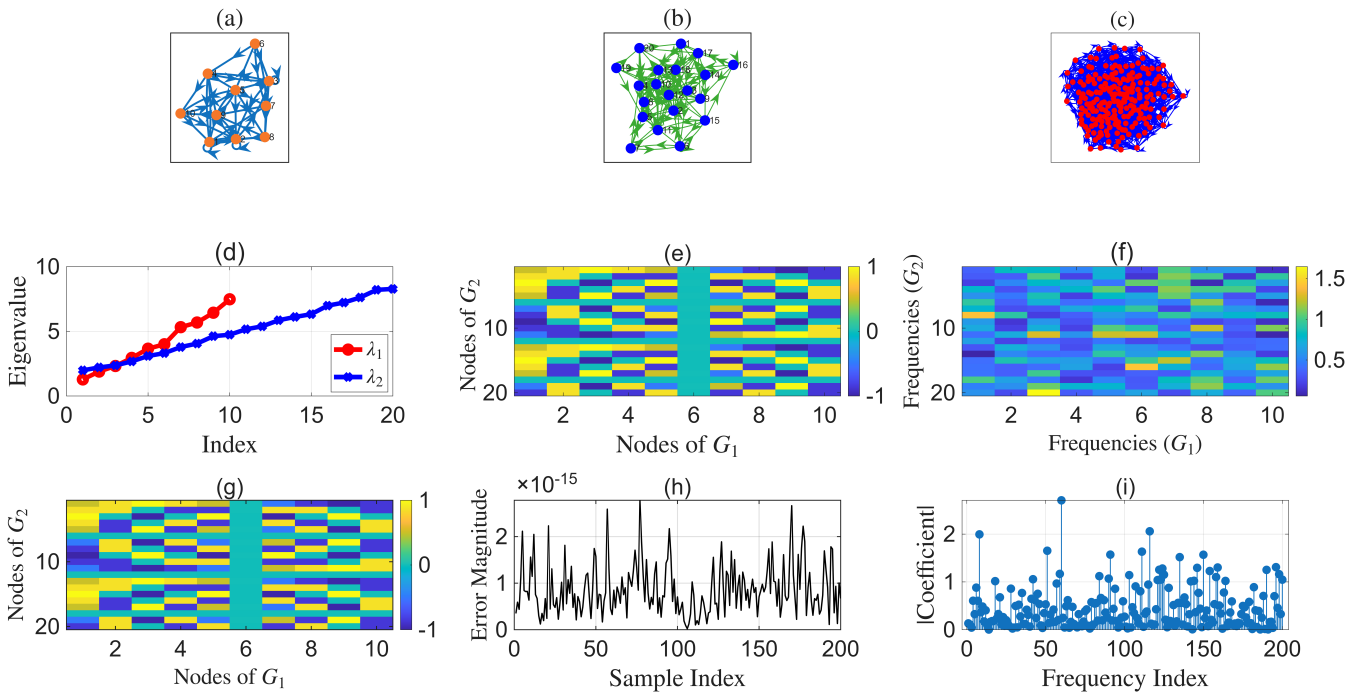}
    \caption{Graph Fourier Transform on the cartesian product graph: (a) Graph $G_{1}$, (b) Graph $G_{2}$, (c) Cartesian product graph $G_{1} \boxtimes G_{2}$, (d) Eigenspectrum of the HRWL, (e) Graph signal, (f) GFT coefficients, (g) Reconstructed signal, (h) Reconstruction error, and (i) Spectral energy distribution.}
    \label{fig:placeholder}
\end{figure}

\vspace{0.2cm}
\textbf{Multi-Dimensional Graph signal Filter:}
In classical signal processing, filtering is performed in the spectral domain by modifying each frequency component through a transfer function:
\[
\widehat{f}_{\mathrm{out}}(\omega)
=
h(\omega)\widehat{f}_{\mathrm{in}}(\omega),
\]
where \(h(\omega)\) denotes the filter response. A similar framework applies to graph signals. Let \(\mathcal{G}=(V,E)\) be an undirected weighted graph with Laplacian matrix \(L\) and eigenvalues \(\{\lambda_k\}_{k=0}^{N-1}\). For a graph spectral kernel \(h:\mathbb{R}_{\ge0}\rightarrow\mathbb{R}\), the filtered graph signal satisfies
\[
\widehat{f}_{\mathrm{out}}(\lambda_k)
=
h(\lambda_k)\widehat{f}_{\mathrm{in}}(\lambda_k),
\]
where \(\widehat{f}_{\mathrm{in}}\) and \(\widehat{f}_{\mathrm{out}}\) denote the Graph Fourier Transform coefficients of the input and output signals, respectively. This framework enables selective manipulation of graph-frequency components and generalizes classical spectral filtering to graph-structured data. Existing graph spectral filtering methods include polynomial spectral filters \cite{shuman2013emerging}, heat kernel filters \cite{MR3889009,shuman2013emerging}, and graph bilateral filters \cite{gadde2013bilateral}.

We propose a multidimensional graph spectral filtering framework that applies filtering directly to the coefficients of the two-dimensional Graph Fourier Transform (2-D GFT) using a bivariate spectral kernel. Unlike conventional one-dimensional graph spectral filters, the proposed approach preserves the intrinsic multidimensional frequency structure of signals on Cartesian product graphs. For \(n=1,2\), let \(\mathcal{G}_n=(V_n,E_n)\) be directed graphs with Laplacian matrices \(L_1\) and \(L_2\), admitting eigendecompositions
\[
L_1 u_{1,k}=\lambda_{1,k}u_{1,k}, \quad
L_2 u_{2,k}=\lambda_{2,k}u_{2,k},
\]
where \(\lambda_{1,k}\) and \(\lambda_{2,k}\) are the ordered Laplacian eigenvalues, and \(u_{1,k}\) and \(u_{2,k}\) are the corresponding orthonormal eigenvectors on \(V_1\) and \(V_2\), respectively.
\begin{definition}[Two-Dimensional Spectral Filtering on Directed Graphs]\rm
Let $G_1$ and $G_2$ be directed graphs, and let
$
f_{\mathrm{in}}: V_1 \times V_2 \rightarrow \mathbb{R}
$
be a graph signal defined on the cartesian product graph $G_1 \boxtimes G_2$. For a spectral kernel
$
h:\mathbb{R}_{\geq 0} \times \mathbb{R}_{\geq 0} \rightarrow \mathbb{C},
$
the filtered signal
$
f_{\mathrm{out}}: V_1 \times V_2 \rightarrow \mathbb{C}
$
is defined in the two-dimensional graph spectral domain by
\[
\widehat{f}_{\mathrm{out}}
\left(
\lambda_{1,k_1},
\lambda_{2,k_2}
\right)
=
h
\left(
\lambda_{1,k_1},
\lambda_{2,k_2}
\right)
\widehat{f}_{\mathrm{in}}
\left(
\lambda_{1,k_1},
\lambda_{2,k_2}
\right),
\]
where $\widehat{f}_{\mathrm{in}}$ and $\widehat{f}_{\mathrm{out}}$ denote the 2-D Graph Fourier Transform coefficients of the input and output signals, respectively.
\end{definition}

Applying a one-dimensional graph spectral filter to the signal $f_{\mathrm{in}}$ produces an output signal $f_{\mathrm{out}}$ whose spectral representation is given by
\begin{align*}
\widehat{f}_{\mathrm{out}}
\left(
\lambda_{1,k_1},
\lambda_{2,k_2}
\right)
=
h
\left(
\lambda_{1,k_1}
+
\lambda_{2,k_2}
\right)
\widehat{f}_{\mathrm{in}}
\left(
\lambda_{1,k_1},
\lambda_{2,k_2}
\right),
\end{align*}
where
$
h:\mathbb{R}_{\geq0}\rightarrow \mathbb{C}
$
denotes the one-dimensional spectral kernel. For the same graph signal, independent one-dimensional spectral filters applied along the two factor graphs yield an output signal $f_{\mathrm{out}}$ whose spectrum is expressed as
\begin{align*}
\widehat{f}_{\mathrm{out}}
\left(
\lambda_{1,k_1},
\lambda_{2,k_2}
\right)
=
h_1
\left(
\lambda_{1,k_1}
\right)
h_2
\left(
\lambda_{2,k_2}
\right)
\widehat{f}_{\mathrm{in}}
\left(
\lambda_{1,k_1},
\lambda_{2,k_2}
\right),
\end{align*}
where
$
h_1:\mathbb{R}_{\geq0}\rightarrow\mathbb{C}
$
and
$
h_2:\mathbb{R}_{\geq0}\rightarrow\mathbb{C}
$
denote the one-dimensional spectral kernels associated with $G_1$ and $G_2$, respectively. However, compared with the proposed two-dimensional graph spectral filtering approach, such separable filtering methods offer reduced flexibility in representing multidimensional spectral characteristics.
\begin{algorithm}[t]
\footnotesize
\caption{Algorithm to Implement the Multi-Dimensional GFT and Spectral Filtering using Hermitian Laplacian}
\label{alg:multivariate_gft_filter}
\begin{algorithmic}

\STATE \textbf{Input:} Directed graphs $\mathcal{G}_1,\mathcal{G}_2$, adjacency matrices $A_1,A_2$, out-degree matrices $D_{1}^{\mathrm{out}},D_{2}^{\mathrm{out}}$, input graph signal $f_{\mathrm{in}}$, rotation parameter $q$, and spectral filter $\widehat{g}(\lambda_{1,i},\lambda_{2,j})$

\vspace{0.1cm}

\STATE \textbf{Steps:}

\STATE \hspace{0.5cm} \textbf{1)} Construct symmetrized adjacency matrices
\[
A_1^{(s)}
=
\frac{A_1+A_1^{T}}{2},
\qquad
A_2^{(s)}
=
\frac{A_2+A_2^{T}}{2}
\]

\STATE \hspace{0.5cm} \textbf{2)} Construct Hermitian phase matrices
\[
\Gamma_q^{(1)}(i,j)
=
e^{i2\pi q(w_{ij}-w_{ji})}
\]
\[
\Gamma_q^{(2)}(i,j)
=
e^{i2\pi q(w_{ij}-w_{ji})}
\]

\STATE \hspace{0.5cm} \textbf{3)} Construct Hermitian Laplacians
\[
L_q^{(1)}
=
D_1^{\mathrm{out}}
-
\Gamma_q^{(1)}\odot A_1^{(s)}
\]
\[
L_q^{(2)}
=
D_2^{\mathrm{out}}
-
\Gamma_q^{(2)}\odot A_2^{(s)}
\]

\STATE \hspace{0.5cm} \textbf{4)} Construct Cartesian product Hermitian Laplacian
\[
L_{\boxtimes}^{q}
=
L_q^{(1)}\otimes I_{N_2}
+
I_{N_1}\otimes L_q^{(2)}
\]

\STATE \hspace{0.5cm} \textbf{5)} Compute eigendecompositions
\[
L_q^{(1)}
=
U_1\Lambda_1U_1^{H}
\]
\[
L_q^{(2)}
=
U_2\Lambda_2U_2^{H}
\]

\STATE \hspace{0.5cm} \textbf{6)} Construct product Fourier basis
\[
U
=
U_1\otimes U_2
\]

\STATE \hspace{0.5cm} \textbf{7)} Compute the Multi-Dimensional HLGFT
\[
\widehat{f}_{\mathrm{in}}
=
U^{H}f_{\mathrm{in}}
\]

\STATE \hspace{0.5cm} \textbf{8)} Construct the spectral filtering matrix
\[
\widehat{G}
=
\operatorname{diag}
\left(
\widehat{g}(\lambda_{1,i},\lambda_{2,j})
\right)
\]

\STATE \hspace{0.5cm} \textbf{9)} Apply spectral graph filtering
\[
\widehat{f}_{\mathrm{out}}
=
\widehat{G}\widehat{f}_{\mathrm{in}}
\]

\STATE \hspace{0.5cm} \textbf{10)} Compute the inverse Multi-Dimensional HLGFT
\[
f_{\mathrm{out}}
=
U\widehat{f}_{\mathrm{out}}
\]

\vspace{0.1cm}

\STATE \textbf{Output:} Filtered graph signal $f_{\mathrm{out}}$

\end{algorithmic}
\end{algorithm}

\section{Comparison between SVD-based GFT and Hermitian Laplacian-based GFT}\label{04}

\begin{figure}[h]
    \centering
    \includegraphics[width=1\linewidth]{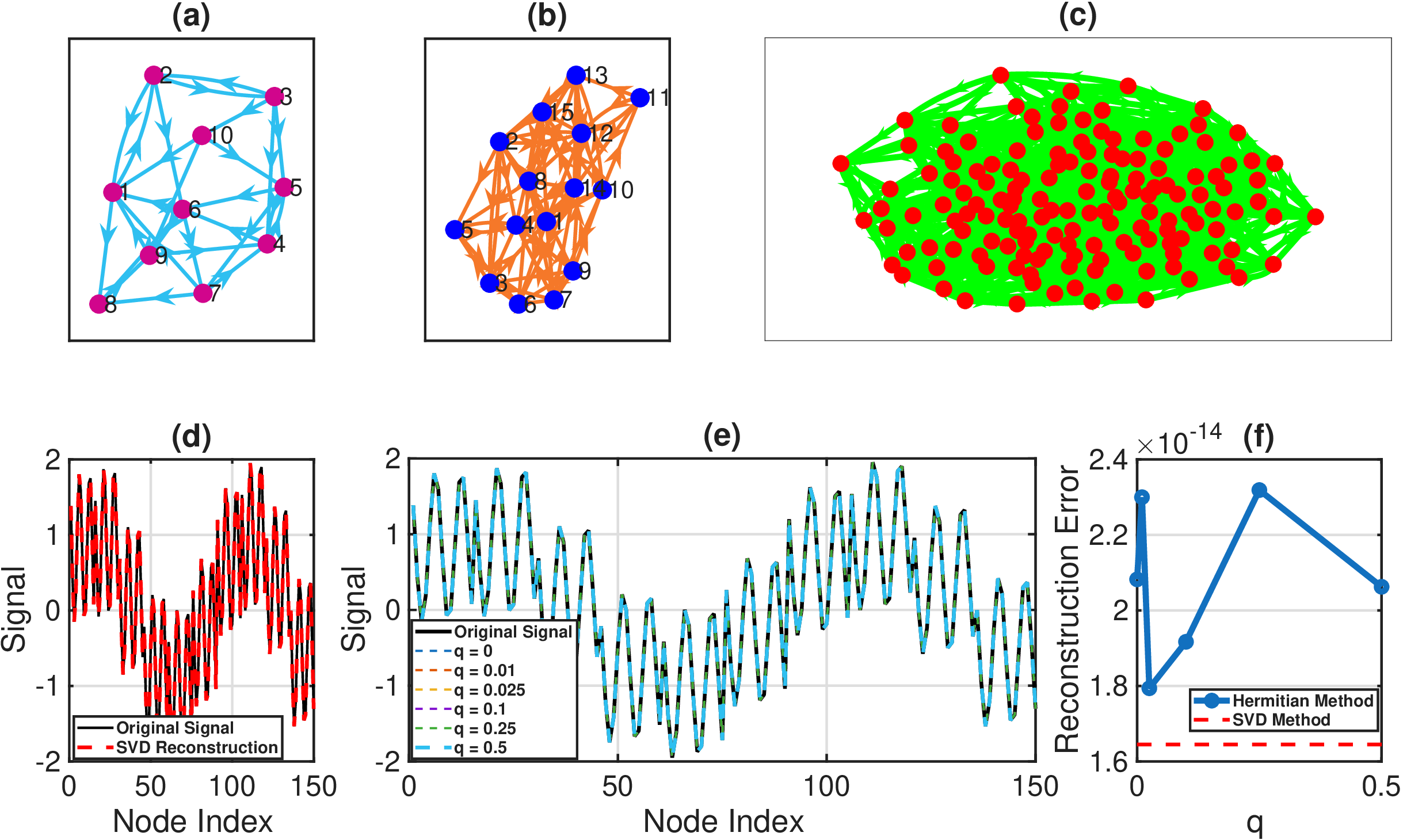}
    \caption{(a) Directed graph $G_{1}$, (b) directed graph $G_{2}$, (c) Cartesian product graph $G_{1}\boxtimes G_{2}$, (d) reconstructed signal using the SVD-based GFT method, (e) reconstructed signals using the Hermitian Laplacian-based GFT method for different values of $q$, and (f) reconstruction error comparison between the SVD-based and Hermitian Laplacian-based methods.}
    \label{fig:Figure6}
\end{figure}

This section compares the SVD-based Cartesian product GFT with the Hermitian Laplacian-based GFT. Two directed graphs of orders \(10\) and \(15\) are considered, with graph signal
\[
f(u_i,v_j)=\sin(i)+\cos(j).
\]
The signal is transformed and reconstructed using both methods. For the Hermitian Laplacian-based approach, the parameter \(q\) is chosen from
\[
q \in \{0,\,0.01,\,0.025,\,0.1,\,0.25,\,0.5\}.
\]
The reconstruction performance and corresponding errors are shown in Figure~\ref{fig:Figure6}.

\begin{table}[htbp]
\centering
\caption{Reconstruction Error Comparison between SVD-based GFT and Hermitian Laplacian-based GFT}
\label{tab:reconstruction_error_comparison}
\renewcommand{\arraystretch}{1.5}

\begin{tabular}{|l|c|c|}
\hline
\textbf{Method} & \textbf{Parameter \(q\)} & \textbf{Reconstruction Error} \\
\hline

SVD-based GFT & -- & \(1.644862 \times 10^{-14}\) \\
\hline

HL-based GFT & 0.000 & \(2.082250 \times 10^{-14}\) \\
 & 0.010 & \(2.299832 \times 10^{-14}\) \\
 & 0.025 & \(1.793846 \times 10^{-14}\) \\
 & 0.100 & \(1.916814 \times 10^{-14}\) \\
 & 0.250 & \(2.318750 \times 10^{-14}\) \\
 & 0.500 & \(2.062520 \times 10^{-14}\) \\
\hline

\end{tabular}
\end{table}

Table~\ref{tab:reconstruction_error_comparison} compares the reconstruction errors of the SVD-based GFT and the Hermitian Laplacian-based GFT for different values of \(q\). Both methods achieve highly accurate reconstruction with negligible errors. While the SVD-based GFT yields the smallest error, the Hermitian Laplacian approach provides stable performance across varying \(q\) values and preserves important Fourier-type spectral properties such as real eigenvalues, orthonormal eigenvectors, energy preservation, and meaningful graph-frequency interpretation, making it well-suited for graph signal processing applications, including:
\begin{itemize}
    \item Graph filtering and signal denoising in directed networks,
    \item Spectral clustering and community detection,
    \item Graph neural networks and deep learning on directed graph data,
    \item Multidimensional spatio-temporal signal analysis in transportation, sensor, and communication networks.
    \item Graph Neural Network for directed graphs.
\end{itemize}
Moreover, the inclusion of the tunable magnetic parameter \(q\) allows the framework to effectively encode edge directionality and asymmetric structural information while maintaining spectral consistency and orthogonality. Owing to its strong theoretical foundation, excellent spectral interpretability, and compatibility with classical signal processing principles, the Hermitian Laplacian framework has emerged as a highly effective tool for a broad range of applications, including image and video processing, brain connectivity analysis, biological and financial network analysis, power grid monitoring, and quantum graph models. Consequently, although SVD-based methods provide excellent numerical reconstruction accuracy, the Hermitian Laplacian approach offers a more comprehensive and physically meaningful spectral framework for directed graph analysis, particularly in applications where orthogonality, spectral ordering, graph smoothness, and Fourier-like signal representations are of primary importance.

\section{Conclusion}

In this paper, we proposed a Graph Fourier Transform framework for cartesian products of directed graphs using the Hermitian Laplacian and Hermitian random walk Laplacian matrices. The proposed methods enable spectral analysis and filtering of signals on directed product graphs while preserving important Fourier-type spectral properties such as real-valued eigenvalues, orthogonal eigenvectors, energy preservation, and meaningful frequency interpretation. Furthermore, a comparison with the existing SVD-based GFT framework demonstrated that the proposed Hermitian Laplacian-based approach achieves comparable reconstruction performance while providing a more physically interpretable, mathematically rigorous, and spectrally consistent framework for multidimensional directed graph signal processing and analysis.

\subsection*{Conflict of Interest}
The authors declare that they have no conflict of interest and no financial or personal relationships that could inappropriately influence the work reported in this paper.

\bibliographystyle{IEEEtran}
\bibliography{bibtex/bib/IEEEexample}

\end{document}